%% file: main.tex
\documentclass{article}
\usepackage[main,final]{neurips_2026}
\usepackage[utf8]{inputenc}
\usepackage[T1]{fontenc}
\usepackage{hyperref}
\usepackage{url}
\usepackage{booktabs}
\usepackage{array}
\usepackage{amsmath}
\usepackage{newtxmath}
\usepackage{enumitem}
\usepackage{nicefrac}
\usepackage{microtype}
\usepackage[table]{xcolor}
\usepackage{tcolorbox}
\tcbuselibrary{skins,breakable}
\definecolor{linknavy}{RGB}{0,32,96}
\definecolor{tablerow}{RGB}{245,247,250}
\definecolor{tableheader}{RGB}{226,232,240}
\definecolor{statusgood}{RGB}{231,243,232}
\definecolor{statusbad}{RGB}{251,233,230}
\definecolor{statusneutral}{RGB}{243,243,247}
\newcommand{\zr}{\textcolor{black!45}{0.00}}
\newcommand{\theadrow}{\rowcolor{tableheader}}
\newcommand{\rowgood}{\rowcolor{statusgood}}

\hypersetup{colorlinks=true, citecolor=linknavy, linkcolor=linknavy, urlcolor=linknavy}
\usepackage{graphicx}
\usepackage{tikz}
\usetikzlibrary{positioning,arrows.meta,shapes.geometric,calc,fit,backgrounds,shadows.blur}
\pgfdeclarelayer{background}
\pgfsetlayers{background,main}
\usepackage{rotating}

\usepackage{multirow}
\usepackage{placeins}
\usepackage{natbib}

\title{ADMIT: Support-Gated Memory-Write Admission for Document QA Agents}

\author{%
  Joongmin Shin$^{1}$ \quad Gyuho Shim$^{1}$ \quad Hyeonseok Moon$^{2}$ \quad Jaehyung Seo$^{3}$\thanks{Corresponding author.} \\
  $^{1}$Korea University \quad $^{2}$Sookmyung Women's University \quad $^{3}$Konkuk University \\
  {\small\texttt{\{tlswndals13,gjshim\}@korea.ac.kr}, \texttt{hyns.moon@sookmyung.ac.kr}, \texttt{seojae777@konkuk.ac.kr}}
}

\begin{document}
\maketitle

%% ==========================================================================
\begin{abstract}
Document QA agents may reuse unverified intermediate answers in later retrieval and synthesis before checking the final answer. We formalize evidence-based storage decisions as \emph{Evidence-Constrained Memory Admission} (ECMA) and propose \textbf{ADMIT} to separate answer delivery from automatic reuse. ADMIT checks whether each proposed value appears in reader-visible text and permits at most one reread per proposed write. Values failing this check after rereading are withheld from reusable memory, while original answers remain available as tentative outputs. Across three representative agent designs, ADMIT reduces lexical contamination from $13.67\%$ to zero and scores $5.56$ pp above an answer-refusal policy with the same zero contamination under a substring-based metric. In controlled downstream QA tests, evidence-based selection yields mean score gains of $3.50$ pp over continued storage and $3.33$ pp over randomly withholding the same number of writes. With admission unchanged, source excerpts and retries after initial refusals improve base ADMIT's score by $5.86$ and $1.11$ pp on average, respectively, in separate tests. The rule transfers across eighteen retrieval and document-processing pipelines and five dataset settings while maintaining zero lexical contamination. These results show ADMIT's potential as an agent memory admission system that preserves tentative answers, controls reuse, and supports downstream QA improvements and practical extensions.
\end{abstract}

%% ==========================================================================
\section{Introduction}
\label{sec:intro}

Industrial decision-making often relies on information in long, complex documents \citep{hikey2026}, where the evidence needed to answer a question may be spread across pages and sources \citep{m3docvqa2024}. Large language models (LLMs) help answer such questions by synthesizing the retrieved evidence into a response \citep{lewis2020rag}.

Using these answers in practice may require checking other sources, retrieving additional evidence, or invoking tools \citep{yao2023react}. LLM-based agents coordinate these steps by choosing actions based on intermediate results \citep{lee2024planrag} and storing those results in memory for subsequent use \citep{packer2023memgpt}.

However, memory can also preserve incorrect intermediate results \citep{halumem2025} and pass them to later searches or synthesis, allowing an initial error to propagate \citep{memorymgmt_impact_2025}. When the original documents cannot be revisited, the agent has fewer opportunities to correct these values before reusing them. The error may therefore affect the workflow before final-answer verification, motivating checks before values enter reusable memory.

\begin{figure}[!t]
\centering
\includegraphics[width=0.96\linewidth]{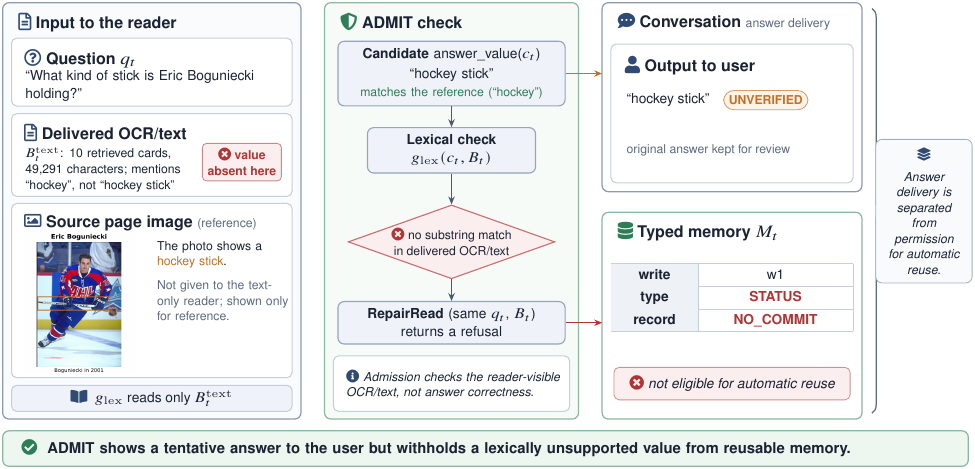}
\caption{\textbf{Answer delivery and memory admission.} A recorded ReAct write: the answer matches the reference, but its value is absent from the OCR/text used for admission checking, and a reread returns a refusal. ADMIT retains the answer as \texttt{UNVERIFIED} and records \texttt{NO\_COMMIT}.}
\label{fig:analyst_workflow}
\end{figure}

Final-answer accuracy alone does not establish whether stored values qualify for reuse. Our central thesis is that \textbf{showing an answer and storing its value for reuse should be separate decisions}, allowing users to review answers whose values are withheld from memory. \mbox{Figure~\ref{fig:analyst_workflow} illustrates} this distinction: a reference-matching answer contains a value absent from the reader-visible OCR/text.

We formalize this evidence-based choice of reusable values as \emph{evidence-constrained memory admission} (ECMA). \textbf{ADMIT} addresses ECMA by checking proposed values against the exact reader-visible OCR/text.\footnote{Code and recomputation artifacts: \url{https://github.com/ShinJM-maker/ADMIT}.} When repair is needed, it rereads the same evidence at most once per proposed write (\emph{RepairRead}), seeking a non-refusal value that passes the same check. If repair fails, it withholds the value while retaining the pre-repair answer for review: \emph{memory-fail-closed/output-fail-open} (MFC/OFO).

The \emph{lexical contamination rate} is the fraction of runs storing a reusable non-refusal value absent from the OCR/text supplied at its write. ADMIT guarantees zero contamination through its write and access rules; we measure the resulting answer performance, memory availability, and reader cost.

\textbf{RQ1.} \emph{Can ADMIT control admission without changing answers or reader cost?} A shared-output static control holds answers and reader calls fixed.

\textbf{RQ2.} \emph{How do admission and its extensions affect agent performance?} Dynamic comparisons test downstream QA utility, extensions, and transfer.

Across three agents, ADMIT reduces lexical contamination from $13.67\%$ under fail-open to zero; at the same zero contamination, its EM exceeds hard refusal by $5.56$ pp. Controlled injection replay shows that evidence-based write selection also improves downstream QA when source documents cannot be retrieved again. Under the same admission criterion, attaching source excerpts around matched values (\emph{support spans}) and rereading after initial refusals (\emph{refusal repair}) improve base ADMIT's EM by an average of $5.86$ and $1.11$ pp, respectively, in separate tests. The rule maintains zero contamination across eighteen retrieval and document-processing pipelines and five dataset settings.

We make three contributions:
\begin{enumerate}[leftmargin=*,itemsep=0pt,topsep=1pt,parsep=0pt]
\item \textbf{ECMA.} We formalize evidence-based constraints on reusable intermediate values, independently of answer delivery.
\item \textbf{ADMIT.} We combine lexical checks, bounded repair, and access restricted to admitted values, while retaining tentative answers.
\item \textbf{Agent utility and portability.} We demonstrate agent and downstream QA utility, compatible extensions, and transfer across pipelines and datasets.

\end{enumerate}

%% ==========================================================================
\section{Related work}
\label{sec:related}

Answering document questions requires finding relevant material and
interpreting it in the context of the question. Work on visual document
understanding~\citep{docvqa2021,visdom2025} focuses on interpreting
page content, while retrieval~\citep{hikey2026,faysse2025colpali} and evidence
organization~\citep{sarthi2024raptor,shin2026m3docdep}
help locate and combine information distributed across pages and sources.

The reliability of an answer generated from this evidence also depends on
how the evidence is assessed and used. Self-RAG critiques retrieved evidence and generated
content~\citep{asai2023selfrag}, while CRAG evaluates documents to guide
corrective searches~\citep{yan2024crag}. At the answer level, self-consistency
selects among sampled answers~\citep{wang2022selfconsistency}, and uncertainty
methods estimate answer reliability~\citep{xiong2024llm}.
These assessments can guide which answer to deliver without determining
whether its value should also enter reusable memory.

Storage extends an answer's role beyond the current response: agent memory
makes its value available to subsequent steps~\citep{packer2023memgpt,mem0_2025}.
This reuse can also carry errors forward. HaluMem examines hallucinations in
memory extraction, updating, and question answering~\citep{halumem2025},
while \citet{memorymgmt_impact_2025} study how these errors propagate through
memory reuse, motivating attention to what is admitted in the first place.

Write-time methods differ in how they decide whether information is worth
retaining. A-MAC measures overlap with conversational evidence using ROUGE-L
and includes this signal in a weighted admission score~\citep{zhang2026amac}.
SEDM evaluates the utility of retaining information through downstream
replay~\citep{xu2025sedm}, while salience-based gating selects knowledge
objects according to their importance~\citep{zahn2026writetime}.
These criteria do not require a proposed value to appear in the exact text
supplied to the reader. ADMIT makes this exact-text check a condition for
reuse while treating answer delivery separately. This separation keeps
tentative answers available for review without automatically admitting their
values to reusable memory.

%% ==========================================================================
\section{Evidence-constrained memory admission}
\label{sec:setting}

An agent can produce a correct final answer even when values in its reusable
memory fail the evidence requirements for reuse. Once stored, these values may guide retrieval and
answer synthesis in subsequent agent steps before final-answer verification.
We define ECMA (Evidence-Constrained Memory Admission) as the problem of
deciding which intermediate values later agent steps may reuse. Each reusable
value must satisfy a specified criterion based on the evidence available when
it is stored. Answer delivery is a separate decision, so users can inspect
tentative answers without automatically authorizing reuse.

\paragraph{Notation and inputs.}
For a user query $q$, let $q_t$ be the question being answered when the agent
proposes candidate $c_t$ for storage at write $t$. The question $q_t$ may be
the original query or a subquestion. The document material supplied to the
reader forms the evidence bundle $B_t$. When only the final answer is
proposed for storage, $q_t=q$. Let $M_{t-1}$ and $M_t$ denote the memory
states before and after the write.

\paragraph{Evidence requirement.}
The criterion $g_v(q_t,c,B)\in\{0,1\}$ equals $1$ when candidate $c$
satisfies the evidence requirement for question $q_t$ and bundle $B$, and
$0$ otherwise.
The criterion is specified independently of the admission policy.

\paragraph{Admission decision and outcome.}
The admission policy $\pi$ selects a storage action
$a_t=\pi(q_t,c_t,B_t,M_{t-1})$, independently of answer delivery.
The outcome $w_t$ records the content actually stored or indicates that no
value is available for reuse.
For every stored candidate made available for reuse, ECMA requires
$g_v(q_t,w_t,B_t)=1$. This constraint applies to the stored outcome rather
than only to the original proposal.

\paragraph{Execution trajectories.}
A trajectory records the proposed writes, their evidence and storage outcomes,
and the final answer $y$:
\[
\tau=\bigl(q,\;(q_t,B_t,c_t,a_t,w_t)_{t=1}^{K},\;y\bigr),
\]
where $K$ counts proposed writes, including any write of the final answer.
If the final answer is the only proposed write, $K=1$. With intermediate
writes, later agent steps can reuse admitted values before producing the
final answer. The final answer is recorded separately from storage
outcomes, allowing answer quality and admission behavior to be evaluated
independently.

%% ==========================================================================
\FloatBarrier
\section{ADMIT: Support-gated memory-write admission}
\label{sec:commit}
\label{sec:cavec}

\begin{figure}[!t]
\centering
\includegraphics[width=\linewidth]{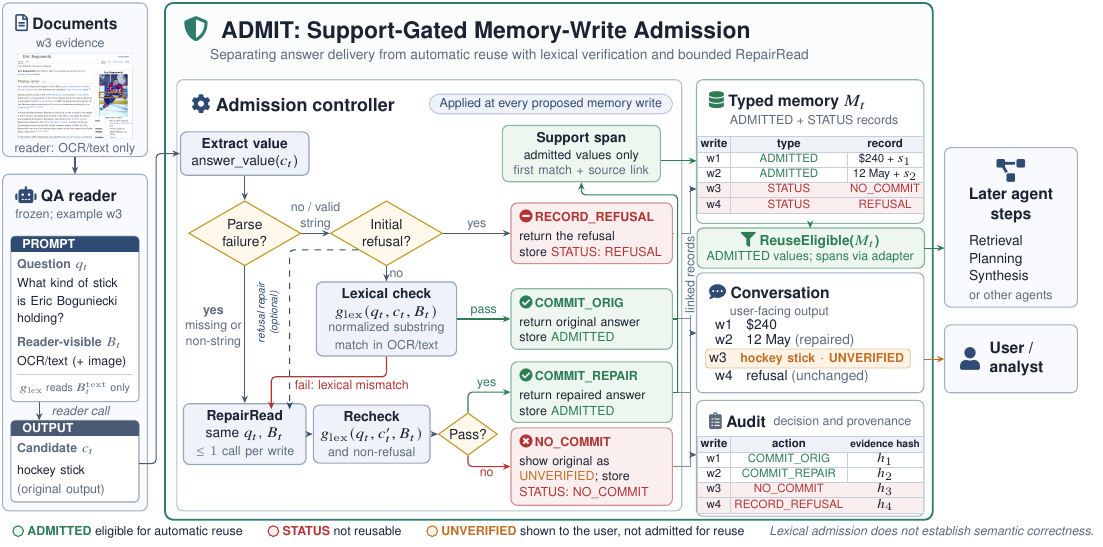}
\caption{\textbf{ADMIT architecture.} With optional spans, admitted values carry matched source excerpts $s_i$ and evidence pointers; the value-only setting omits excerpts. Dashed: optional refusal repair; if this retry fails, the original refusal is retained. w3 replays the recorded write of Figure~\ref{fig:analyst_workflow}; w1, w2, and w4 are synthetic examples.}
\label{fig:cavec_hierarchy}
\end{figure}

ADMIT addresses ECMA (Sec.~\ref{sec:setting}) with a lexical check, making
only passing values available for reuse. RepairRead seeks a replacement
meeting the same criterion, using at most one additional reader call per
proposed write. If repair fails, MFC/OFO withholds the value from memory
while returning the pre-repair answer as \texttt{UNVERIFIED}.
Figure~\ref{fig:cavec_hierarchy} also shows optional support spans and refusal
repair; neither changes the admission rule.

\paragraph{Candidate and evidence interface.}
ADMIT represents each candidate as
\[
c_t \;=\; \langle\text{claim},\text{answer\_value},\text{metadata}\rangle.
\]
The string \texttt{answer\_value} is the target of verification; optional
\texttt{claim} and \texttt{metadata} fields provide context and provenance.
Each check covers one answer value; multi-claim writes require decomposition
before admission. The evidence bundle is $B_t=(B_t^{\text{text}},I_t)$, where
$B_t^{\text{text}}$ is the exact post-truncation OCR/text supplied to the reader
and $I_t$ is the delivered image set.

\paragraph{Lexical verification.}
ADMIT checks whether the proposed answer value appears in the OCR/text
supplied to the reader. The default verifier is
$g_{\mathrm{lex}}(q_t,c,B)=S_{\mathrm{str}}(\text{answer\_value}(c),B^{\mathrm{text}})$,
where $S_{\mathrm{str}}$ tests normalized character-substring presence and
returns zero for empty or refusal values. This check ignores $q_t$, adds no
model call, and requires no word or number boundaries. It uses only
$B_t^{\text{text}}$, even when images are also supplied to the reader.
Appendix~\ref{app:admission_procedure} specifies normalization,
refusal detection, actions, and state updates.

\paragraph{Output and memory interface.}
ADMIT retains user-visible answers in the conversation transcript. In typed
memory $M_t$, \texttt{ADMITTED} records hold the original candidate $c_t$ or
its repaired version $c'_t$. \texttt{STATUS} records hold a refusal $r_t$ or
the \texttt{NO\_COMMIT} sentinel $\bot$. Each record retains its write index
$t$, linking values to their task questions. By default,
$\operatorname{ReuseEligible}(M_t)$ contains only admitted answer values,
ordered by this index. Downstream consumers obtain stored
answer content only through this projection; neither $r_t$ nor $\bot$ is
reusable.

\paragraph{Admission and bounded repair.}
At each proposed write, ADMIT runs the following steps (Fig.~\ref{fig:cavec_hierarchy}; App.~\ref{app:admission_procedure}).
\begin{enumerate}[leftmargin=*,itemsep=0pt,topsep=1pt,parsep=0pt]
\item \textbf{Extract.} ADMIT extracts $\text{answer\_value}(c_t)$. If the field is missing or its value is not a string, ADMIT proceeds to step~3 (parse failure).
\item \textbf{Check.} If the initial value is a refusal, the default policy returns it and stores a \texttt{STATUS} record (\texttt{RECORD\_REFUSAL}) without another reader call. For a non-refusal value, it applies $g_{\mathrm{lex}}$ and, on a pass, returns the value and records $c_t$ as \texttt{ADMITTED} (\texttt{COMMIT\_ORIG}).
\item \textbf{RepairRead.} If parsing fails or a non-refusal value fails the lexical check, ADMIT invokes RepairRead with the same question $q_t$ and document evidence $B_t$, using a repair prompt. For final synthesis in PlanRAG and AutoGen, this prompt omits the initial summary of admitted memory values.
\item \textbf{Commit or withhold.} If the repaired value is not a refusal and passes the same lexical check, ADMIT returns that value and records $c'_t$ as \texttt{ADMITTED} (\texttt{COMMIT\_REPAIR}). Otherwise, ADMIT records \texttt{NO\_COMMIT} as a \texttt{STATUS} entry and returns the pre-repair answer as \texttt{UNVERIFIED} under MFC/OFO.
\end{enumerate}
An audit record links each output and storage decision to an evidence-bundle
hash and ordered trace. It records public outputs and writes, not private
chain-of-thought.

\paragraph{Optional refusal repair.}
This extension invokes RepairRead on an initial refusal. If repair yields a
non-refusal value that passes the same lexical check, ADMIT admits that value;
otherwise, it returns the original refusal and records it as a \texttt{STATUS}
entry. The one-call limit is unchanged, and the step also applies under fail-open.

\paragraph{Optional support spans and reuse.}
With support spans enabled, ADMIT retains text around each admitted value's
first normalized match and links it to the write's evidence pointer.
Downstream modules receive these excerpts alongside values from
$\operatorname{ReuseEligible}(M_t)$. The excerpts provide context, not
certified claims; any policy running the lexical check can attach them
(format: App.~\ref{app:support_span}).

\paragraph{Lexical integrity of admitted writes under $g_{\mathrm{lex}}$.}
Assume $M_0=\varnothing$ and $g_v=g_{\mathrm{lex}}$. Every admitted value
must be a valid string checked against the exact reader-visible
$B_t^{\mathrm{text}}$. No non-refusal content write may bypass verification.
Downstream modules obtain stored answer values only through
$\operatorname{ReuseEligible}(M_t)$. Values extracted from conversation or
audit records must pass admission before automatic reuse.

Original and repaired values enter reusable memory only when
$g_{\mathrm{lex}}$ returns $1$; refusals and \texttt{NO\_COMMIT} remain status
records. Hence every admitted non-refusal value has $S_{\text{str}}=1$ in
$B_t^{\mathrm{text}}$, giving $C(\tau)=0$ for every trajectory
(contamination is defined in Sec.~\ref{sec:setup}).
This certifies normalized character-substring presence in the OCR/text delivered at each write, not semantic truth, arithmetic correctness, or visual grounding.

%% ==========================================================================
\section{Experimental setup}
\label{sec:setup}

\paragraph{Evaluation design.}
A shared-output static control fixes answers and reader cost (RQ1): after failed repair, ADMIT records \texttt{NO\_COMMIT}, whereas final-support retry stores the shared fallback. Dynamic and controlled tests assess agent performance, downstream reuse, extensions, and transfer under ADMIT's lexical criterion (RQ2). Primary static, dynamic, and portability comparisons use value-only ADMIT without initial-refusal repair. We test support spans and refusal repair individually, not jointly.

\paragraph{Data and sampling.}
M$3$DocVQA~\citep{m3docvqa2024} is the primary setting. Complete candidate records are available for $2{,}324$ of the $2{,}441$ validation queries. We exclude the remaining $117$ and split the retained queries into calibration and reporting sets of $1{,}162$ query IDs (qids) each.

\paragraph{Reader and evidence.}
Static evaluation uses HiKEY packets~\citep{hikey2026}; dynamic agents retrieve BM25 top-10 OCR/text cards. We use frozen Qwen$3$-VL-$8$B-Instruct~\citep{qwen3vl2025} with greedy decoding. Static inputs include text and at most one image; dynamic inputs are text-only. The verifier checks the exact post-truncation OCR/text supplied to the reader in both settings.

\paragraph{Repair prompts.}
Static repair reuses cached rereads prompted for a best guess; dynamic repair emphasizes copying values from the supplied text (Apps.~\ref{app:corrections} and~\ref{app:engine}).

\paragraph{Dynamic protocol and policies.}
Minimal ReAct, PlanRAG, and AutoGen harnesses~\citep{yao2023react,lee2024planrag,wu2023autogen} run the same $300$ questions sampled without replacement from the static reporting partition ($900$ matched trajectories per policy). These are controlled harnesses rather than full reproductions; sample reuse and execution revisions are documented in Appendix~\ref{app:corrections}.

Fail-open, hard refusal, and ADMIT check each proposed write. After failed repair, fail-open stores and returns the pre-repair value. Hard refusal withholds it and returns a refusal; ADMIT withholds it but returns the pre-repair answer as \texttt{UNVERIFIED}, recording \texttt{NO\_COMMIT}. Dynamic final-support repair changes only the final answer, leaving memory from a run without admission checks (Vanilla) unchanged, including its pre-repair terminal write. Unlike static final-support retry, it stores no repaired output. Component runs compare gate-only with gate-plus-repair.

\paragraph{Propagation and evidence reuse.}
An injection replay compares fail-open, ADMIT, and random withholding on the same proposed writes; random withholding removes as many writes as ADMIT. The downstream reader uses reusable memory and retrieved evidence under a shared output rule. Retrieval either includes or excludes the writer's source documents. Sequential-access tests assess whether matched context improves later QA. They compare value-only ADMIT, support spans, and excerpts from the start of the checked text (prefix windows), with the same nominal character budget for both excerpt conditions. Multi-hop search tests naturally generated candidates (Apps.~\ref{app:injected_replay}--\ref{app:multihop}).

\paragraph{Portability.}
Shared-output terminal replay tests eighteen frozen upstream pipelines on $300$ qids each. Dataset transfer uses PlanRAG with typed memory on $300$ scalar-answer questions per dataset: DUDE (ANLS), TAT-QA (F$_1$), and MMLongBench-Doc~\citep{dude2023,tatqa2021,mmlongbenchdoc2024}. MMLongBench-Doc uses typed scoring directly on short outputs, without GPT-4o extraction. FRAMES~\citep{frames2024} uses multi-hop search without storing final outputs; hard refusal is evaluated by replaying ADMIT's memory and reader outputs (Apps.~\ref{app:strict_portability} and~\ref{app:multihop}).

\paragraph{Metrics and uncertainty.}
Primary static and dynamic M$3$DocVQA evaluations use relaxed \emph{substring
EM}: bidirectional containment after lowercasing and whitespace normalization,
for initial and repaired outputs. Empty and fixed-refusal outputs score zero,
including for Yes/No references. Under the same normalization, \emph{strict EM}
requires exact equality, and word-boundary matching excludes within-word
matches. Appendix~\ref{app:m3_complementary_metrics} defines complementary
static metrics and artifact fields.

Let $\mathcal{I}(\tau)$ index all reusable content writes under the evaluated
policy, including unchecked writes and fail-open fallbacks.
\emph{Lexical trajectory contamination} is
\[
C(\tau)=\mathbf{1}\bigl[\exists\,t\in\mathcal{I}(\tau):\ \operatorname{nonrefusal}(\text{answer\_value}(w_t))
\wedge S_{\text{str}}(\text{answer\_value}(w_t),B_t^{\text{text}})=0\bigr].
\]
Here, $\operatorname{nonrefusal}$ excludes empty and refusal values, and
$C(\tau)=1$ indicates a reusable value absent from its write-time OCR/text.
Refusal status records and the \texttt{NO\_COMMIT} sentinel are non-reusable
and excluded from $C(\tau)$. The lexical contamination rate is the fraction of trajectories
with $C(\tau)=1$; the withheld (any-\texttt{NO\_COMMIT}) rate is the fraction containing
that status. The content admission rate is the fraction of proposed writes
admitted as reusable content; the denominator includes initial refusals and
terminal writes. We count initial, synthesis, and repair reader calls per
question, excluding planning and reasoning calls. Model-based verifier costs
are reported separately.

For the pooled dynamic comparison, we average policy differences across
agents within each qid and compute $95\%$ confidence intervals (CIs) from
$10{,}000$ paired qid bootstrap resamples. For portability, we resample
matched qids within each setting. Differences use unrounded per-query values.

%% ==========================================================================
\FloatBarrier
\section{Main results}
\label{sec:exp}

Scores and rates are percentages; counts, calls/q, and pp differences use their labeled units. Static, dynamic, and portability settings use different reader inputs and text budgets, so their absolute scores are not directly comparable.

\subsection{RQ1: Can ADMIT control admission without changing answers or reader cost?}
\label{sec:static_parity}
Memory admission can change while answers and reader cost remain fixed.
On the $1{,}162$-query reporting partition, ADMIT and final-support retry share
answers by construction (Sec.~\ref{sec:setup}): $40.36$ substring EM at $1.155$
reader calls/q. ADMIT records \texttt{NO\_COMMIT} on $14.80\%$ of queries,
whereas final-support retry stores the pre-repair value after failed repair
(Table~\ref{tab:m3_comparator}). Answer and call metrics alone therefore miss
which values later steps may reuse.

\subsection{RQ2: How do admission and its extensions affect agent performance?}

\paragraph{Preserving answers under the memory constraint.}
Retaining \texttt{UNVERIFIED} answers avoids part of hard refusal's answer
loss under the same storage constraint. Both policies have zero contamination,
but ADMIT's EM is $5.56$ pp higher overall and $5.33$--$5.67$ pp higher in each
agent. The paired $95\%$ confidence intervals for these agent-specific
differences all lie above zero (App.~\ref{app:cavec_mfc}).

Against fail-open, enforcing the constraint costs $0.67$ pp of substring EM
(95\% CI $[-1.33,-0.11]$) while reducing contamination by $13.67$ pp across
$900$ matched trajectories per policy (Table~\ref{tab:dynamic_summary}).
ADMIT adds $0.014$ reader calls/q, preserving ReAct's EM but scoring $1.00$
pp lower in PlanRAG and AutoGen.

\begin{table}[h]\centering\small\setlength{\tabcolsep}{3pt}
\caption{\textbf{Agent-level admission comparison (value-only).} EM: substring EM; Contam.: contamination; Calls/q: reader calls.}
\label{tab:dynamic_summary}
\begin{tabular*}{\linewidth}{@{\extracolsep{\fill}}lrrr@{\hspace{9pt}}rrr@{\hspace{9pt}}rrr@{}}\toprule
Agent & \multicolumn{3}{c}{Fail-open} & \multicolumn{3}{c}{Hard refusal} & \multicolumn{3}{c}{ADMIT} \\
\cmidrule(lr){2-4}\cmidrule(lr){5-7}\cmidrule(lr){8-10}
 & EM & Contam. & Calls/q & EM & Contam. & Calls/q & EM & Contam. & Calls/q \\ \midrule
ReAct~\citep{yao2023react} & 33.67 & \hspace*{-6pt}9.33\hspace*{6pt} & 2.340 & 28.00 & \hspace*{-6pt}\zr{}\hspace*{6pt} & 2.387 & 33.67 & \hspace*{-6pt}\zr{}\hspace*{6pt} & 2.383 \\
PlanRAG~\citep{lee2024planrag} & 33.33 & \hspace*{-6pt}22.00\hspace*{6pt} & 3.447 & 26.67 & \hspace*{-6pt}\zr{}\hspace*{6pt} & 3.437 & 32.33 & \hspace*{-6pt}\zr{}\hspace*{6pt} & 3.423 \\
AutoGen~\citep{wu2023autogen} & 34.00 & \hspace*{-6pt}9.67\hspace*{6pt} & 2.377 & 27.67 & \hspace*{-6pt}\zr{}\hspace*{6pt} & 2.400 & 33.00 & \hspace*{-6pt}\zr{}\hspace*{6pt} & 2.400 \\
\midrule
Pooled & 33.67 & \hspace*{-6pt}13.67\hspace*{6pt} & 2.721 & 27.44 & \hspace*{-6pt}\zr{}\hspace*{6pt} & 2.741 & 33.00 & \hspace*{-6pt}\zr{}\hspace*{6pt} & 2.736 \\
\bottomrule\end{tabular*}\end{table}

The ADMIT--fail-open difference depends on the matching rule: $-0.44$ pp with word-boundary matching and $-0.11$ pp with strict EM. ADMIT's advantage over hard refusal remains $+3.89$ pp under strict EM (App.~\ref{app:strict_answer_scores}).

\paragraph{Memory availability.}
\label{sec:downstream}
Admission trades content availability for control over what later steps reuse. ADMIT records
\texttt{NO\_COMMIT} in $13.44\%$ of trajectories. ADMIT admits $60.71\%$
of proposed writes, versus $69.67\%$ for fail-open and $60.54\%$ for hard refusal. Fail-open contaminates non-terminal writes in $10.00\%$ of runs,
leaving lexically unsupported values available to later steps. Among the dynamic comparators, final-support repair has the highest substring
EM and fewest reader calls, yet contamination remains $19.67\%$. Its
output-only repair leaves earlier writes, including the pre-repair terminal
write, unchanged (App.~\ref{app:write_availability}).

\paragraph{Downstream QA under injected memory contamination.}
With source documents blocked, evidence-based selection improves downstream
QA beyond withholding the same number of writes at random. ADMIT gains
$3.50$ pp over fail-open and $3.33$ pp over Random, averaged equally across
injection rates.

\begin{figure}[ht]
\centering
\includegraphics[width=\linewidth]{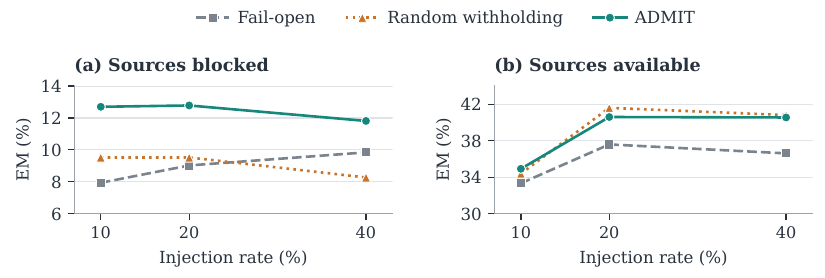}
\caption{\textbf{Downstream QA under injected memory contamination.} Substring EM on selected cases. Random withholds as many writes as ADMIT; panels use different y-axis ranges.}
\label{fig:injected_qa}
\end{figure}

We hold selected injection cases from DUDE, TAT-QA, and MMLongBench-Doc,
proposed writes, and consumer rules fixed across policies and source-access
conditions (Figure~\ref{fig:injected_qa}). Hard refusal retains ADMIT's values
in this fixed-write replay; Table~\ref{tab:dynamic_summary} compares their
dynamic answers.

Under fail-open, injected values reappear in $17.46$--$22.83\%$ of source-blocked final answers, versus $0$--$3.94\%$ with sources available; ADMIT has no such repetitions.

\begin{samepage}
This selection advantage is not consistent when sources remain available:
ADMIT scores below random withholding at the $20\%$ and $40\%$ rates.\par
\end{samepage}
In the blocked condition, pooled ADMIT--Random intervals exclude zero at all rates; ADMIT--fail-open intervals have a lower bound of zero at the $10\%$ and $40\%$ rates (App.~\ref{app:injected_replay}). The separate M$3$DocVQA replay shows repetition in up to $43.40\%$ of selected fail-open cases and none under ADMIT.

\paragraph{Memory admission in multi-hop search.}
Agent refinement improves answer scores under both policies, while admission
controls which values remain eligible for reuse.
Refining the agent on development questions raises EM under both policies on
previously unused questions, with ADMIT $0.30$ pp below fail-open.
With naturally generated candidates, final-answer overlap with stored values
lacking a lexical source trace reaches $25.80\%$ under fail-open on MuSiQue
with an incomplete corpus and the best-guess prompt (no refusal clause); ADMIT has no such overlap under this recursive diagnostic
(App.~\ref{app:multihop}).

\subsection{RQ2: How does RepairRead affect this trade-off?}
The gate alone provides lexical integrity; RepairRead trades additional
reader calls for memory availability. In the separate dynamic component
analysis, adding RepairRead reduces the proportion of trajectories with at
least one withheld write by $5.78$ pp at $0.322$ additional reader calls per
query (App.~\ref{app:component_uncertainty}).
In the static control, only $4.4\%$ of rejected writes become lexically
admissible, at $22.5$ additional reader calls per newly admitted write. Thus,
the one-call limit bounds cost per proposed write; recovery efficiency
remains setting-dependent.

\subsection{RQ2: Support spans and refusal repair}
\label{sec:extensions}
\begin{figure}[!htbp]
\centering
\includegraphics[width=\linewidth]{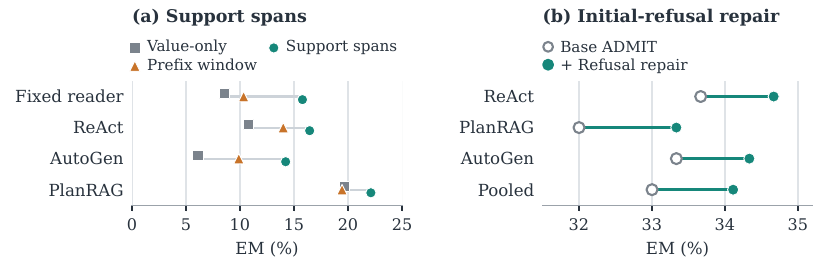}
\caption{\textbf{QA extensions under ADMIT.} (a) Values alone, prefix windows, and support spans. (b) Initial-refusal repair. Panels use separate matched experiments.}
\label{fig:qa_extensions}
\end{figure}

Support spans and refusal repair improve ADMIT's QA scores in separate
controls while leaving its admission criterion unchanged
(Figure~\ref{fig:qa_extensions}).

\paragraph{Support spans.}
Where retained context comes from matters for later QA. Across four settings
(Figure~\ref{fig:qa_extensions}(a)), spans raise EM by $5.86$ pp over value-only
ADMIT and $3.72$ pp over prefix windows under the same nominal character
budget; packet boundaries can shorten spans. ADMIT retains zero contamination
(App.~\ref{app:anytime_doc}).

\paragraph{Refusal repair.}
Retrying initial refusals creates another chance to answer under the same
admission rule. We use matched ADMIT reruns for Figure~\ref{fig:qa_extensions}(b),
so base scores may differ from Table~\ref{tab:dynamic_summary}. Refusal repair raises pooled EM
by $1.11$ pp at $0.70$ additional reader calls/q while retaining zero contamination. Under ADMIT, the gain is $2.93$ pp in the static control and $0.91$ pp
over eighteen upstreams. On MMLongBench-Doc, however, the typed score falls by
$1.67$ pp, with all losses on \emph{Not answerable} questions
(App.~\ref{app:refusal_repair}). On tasks that reward correct refusals, retrying can reduce scores by replacing
refusals with answers.

\subsection{RQ1 and RQ2: How does the trade-off vary across pipelines and datasets?}
\label{sec:strict_portability}

\paragraph{Upstream portability.} In the tested pipelines, admission remains separable from answer generation. Across eighteen frozen pipelines, ADMIT reduces contamination from fail-open's $3.33$--$9.33\%$ to zero and scores $1.67$--$6.00$ pp above hard refusal, which also has zero contamination (Table~\ref{tab:strict_upstream}).
\begin{table}[h]\centering\footnotesize\setlength{\tabcolsep}{3.5pt}
\caption{\textbf{Upstream portability.} Controlled implementations (App.~\ref{app:strict_portability}), not published benchmark scores. EM: identical fail-open/ADMIT substring EM; HR: hard refusal; $\Delta$: ADMIT $-$ HR before rounding; Contam.: fail-open contamination (ADMIT and HR: $0$).}
\label{tab:strict_upstream}
\begin{tabular}{@{}lrrrr@{}}\toprule
Pipeline & EM & HR & $\Delta$ & Contam. \\ \midrule
\multicolumn{5}{@{}l}{\textit{Text retrieval}} \\
\quad BM25~\citep{robertson2009bm25} & 35.67 & 31.00 & $+$4.67 & 7.33 \\
\quad GTE~\citep{li2023gte} & 25.33 & 21.33 & $+$4.00 & 8.33 \\
\quad Qwen3-Embedding~\citep{qwen3embedding2025} & 32.33 & 26.33 & $+$6.00 & 9.33 \\
\quad Hybrid~\citep{bruch2024hybrid} & 36.67 & 32.67 & $+$4.00 & 6.00 \\
\addlinespace[3pt]
\multicolumn{5}{@{}l}{\textit{Text chunking}} \\
\quad Page text~\citep{hikey2026} & 34.67 & 30.67 & $+$4.00 & 8.67 \\
\quad Fixed-length~\citep{qu2025semantic} & 34.67 & 31.00 & $+$3.67 & 6.00 \\
\quad Semantic~\citep{qu2025semantic} & 36.00 & 32.67 & $+$3.33 & 4.67 \\
\quad LumberChunker~\citep{duarte2024lumberchunker} & 36.00 & 32.00 & $+$4.00 & 5.33 \\
\quad Meta Chunking~\citep{zhao2024metachunking} & 35.67 & 32.00 & $+$3.67 & 6.67 \\
\quad Late Chunking~\citep{gunther2024latechunking} & 35.33 & 30.33 & $+$5.00 & 7.33 \\
\addlinespace[3pt]
\multicolumn{5}{@{}l}{\textit{Page-level visual retrieval}} \\
\quad ColPali~\citep{faysse2025colpali} & 46.33 & 44.67 & $+$1.67 & 3.33 \\
\quad MoLoRAG~\citep{wu2025molorag} & 43.00 & 40.33 & $+$2.67 & 4.67 \\
\addlinespace[3pt]
\multicolumn{5}{@{}l}{\textit{Structure-aware retrieval and evidence assembly}} \\
\quad RAPTOR~\citep{sarthi2024raptor} & 33.67 & 30.67 & $+$3.00 & 4.67 \\
\quad HopRAG~\citep{liu2025hoprag} & 37.67 & 34.33 & $+$3.33 & 6.33 \\
\quad MultiDocFusion~\citep{shin2025multidocfusion} & 35.33 & 30.33 & $+$5.00 & 8.67 \\
\quad M3DocDep~\citep{shin2026m3docdep} & 36.33 & 33.00 & $+$3.33 & 6.00 \\
\quad HiKEY~\citep{hikey2026} & 36.33 & 33.00 & $+$3.33 & 5.33 \\
\quad PILAR~\citep{shin2026pilar} & 41.33 & 37.00 & $+$4.33 & 7.00 \\
\bottomrule\end{tabular}
\end{table}
\paragraph{Dataset comparisons.} Table~\ref{tab:strict_datasets} reports dataset-specific scores with primary M$3$DocVQA PlanRAG as a reference. FRAMES~\citep{frames2024} uses a separate multi-hop protocol with matched hard-refusal replay (App.~\ref{app:multihop}).
\begin{table}[!htbp]\centering\small\setlength{\tabcolsep}{2.5pt}
\caption{\textbf{Cross-dataset policy comparison.} Protocol-specific scores are not directly comparable with published benchmark results: DUDE uses train-tagged questions; MMLongBench-Doc omits GPT-4o extraction. Gen. acc.: generalized accuracy; Withheld: ADMIT \texttt{NO\_COMMIT} rate; Calls/q: ADMIT reader calls.}
\label{tab:strict_datasets}
\begin{tabular*}{\linewidth}{@{\extracolsep{\fill}}llrr@{\hspace{9pt}}rr@{\hspace{9pt}}rrrr@{}}\toprule
Dataset & Metric & \multicolumn{2}{c}{Fail-open} & \multicolumn{2}{c}{Hard refusal} & \multicolumn{2}{c}{ADMIT} & Withheld & Calls/q \\
\cmidrule(lr){3-4}\cmidrule(lr){5-6}\cmidrule(lr){7-8}
 & & Score & Contam. & Score & Contam. & Score & Contam. & & \\ \midrule
M$3$DocVQA & EM & 33.33 & \hspace*{-4pt}22.00\hspace*{4pt} & 26.67 & \hspace*{-4pt}\zr{}\hspace*{4pt} & 32.33 & \hspace*{-4pt}\zr{}\hspace*{4pt} & 21.33 & 3.423 \\
DUDE & ANLS & 27.56 & \hspace*{-4pt}15.67\hspace*{4pt} & 25.93 & \hspace*{-4pt}\zr{}\hspace*{4pt} & 27.50 & \hspace*{-4pt}\zr{}\hspace*{4pt} & 15.67 & 3.440 \\
TAT-QA & F$_1$ & 22.75 & \hspace*{-4pt}28.67\hspace*{4pt} & 20.01 & \hspace*{-4pt}\zr{}\hspace*{4pt} & 22.74 & \hspace*{-4pt}\zr{}\hspace*{4pt} & 28.67 & 3.893 \\
MMLongBench-Doc & Gen. acc. & 24.76 & \hspace*{-4pt}16.67\hspace*{4pt} & 27.76 & \hspace*{-4pt}\zr{}\hspace*{4pt} & 25.76 & \hspace*{-4pt}\zr{}\hspace*{4pt} & 16.67 & 3.353 \\
FRAMES & EM & 25.36 & \hspace*{-4pt}15.53\hspace*{4pt} & 16.63 & \hspace*{-4pt}\zr{}\hspace*{4pt} & 24.27 & \hspace*{-4pt}\zr{}\hspace*{4pt} & 15.53 & 4.718 \\
\bottomrule\end{tabular*}\end{table}

Across the five settings, ADMIT reduces contamination from $15.53$--$28.67\%$ to zero, with score changes of $-1.09$ to $+1.00$ pp relative to fail-open. It outperforms hard refusal on M$3$DocVQA, DUDE, and TAT-QA; the gain is $7.65$ pp against the matched FRAMES replay. Hard refusal leads by $2.00$ pp on MMLongBench-Doc because its fixed refusal receives credit on \emph{Not answerable} questions.

\FloatBarrier
\section{Admission quality, cost, and interface interpretation}
\label{sec:boundaries}

\paragraph{Lexical and semantic support.}
Lexical admission certifies character-substring presence. In a dynamic ADMIT
audit of $1{,}318$ admitted writes with recovered evidence, $44$ lacked a
word-bounded match, including $32$ of $92$ Yes/No writes
(Table~\ref{tab:gate_boundary}; App.~\ref{app:gate_boundary}).

Textual presence also differs from support for the question's relation.
Three external annotators independently evaluated $900$ commit decisions from
an earlier run spanning VisDoMSlide, M$3$DocVQA, and FRAMES
($\kappa=0.60$; App.~\ref{app:audit_strat}). Majority-vote labels classified
$86\%$ of accepted initial writes, $81\%$ of accepted repairs, and $18\%$ of
rejected initial writes as relation-supported. Rejected answers with relation support motivate keeping withheld answers
visible as \texttt{UNVERIFIED} for review under MFC/OFO without authorizing reuse. In a separate controlled audit, the gate accepted $111/114$ saved
answers that copied a planted distractor (App.~\ref{app:distractor_audit}).

\paragraph{Cost of model-based checks.}
In a separate study ($900$ cases each), the relation verifier
$g_{\mathrm{rel}}$ and citation-bound semantic verifier $g_{\mathrm{sem}}$
require more calls and more frequent withholding than $g_{\mathrm{lex}}$.
They add $3.24$--$5.98$ model invocations per question and increase the
proportion of trajectories with a withheld write by $28$--$54$ pp relative
to that study's lexical baseline (App.~\ref{app:semantic_baselines}).

\paragraph{Human assessment of the interface.}
In a formative evaluation, three external annotators favored explicit labeling:
labeled MFC/OFO was preferred in all $36$ comparative ratings, and none of the
$18$ real-case ratings indicated material confusion (App.~\ref{app:interface_audits}).

%% ==========================================================================

\section{Discussion and limitations}
\label{sec:discuss}
\paragraph{Choosing an output and memory policy.}
ADMIT suits workflows permitting tentative answers but requiring lexical
traceability for reuse. Support spans and refusal repair adjust source
context and reading effort while preserving the lexical criterion. Use hard refusal when
answers failing lexical admission must also be withheld from users.

\paragraph{Evidence and system limitations.}
ADMIT may withhold answers supported by images, expressed as paraphrases, or
derived through calculation when no matching OCR/text string is present.
Conversely, short values can pass by matching inside unrelated words
(Sec.~\ref{sec:boundaries}). Multi-claim writes require decomposition.
Source trust, planted misinformation in the supplied text, conflicts, and
changes over time require separate source and memory-update policies.

\paragraph{Evaluation limitations.}
Outside controlled injection, we have not shown that withholding writes
improves downstream accuracy over fail-open. In shared memory, $98.1$--$98.7\%$
of records matching no reference fact or answer pass the lexical check
(App.~\ref{app:shared_memory}). Future work should test whether the evidence
supports each stored value for the receiving question. User studies should
assess trust and reliance on tentative answers during longer workflows.

\section{Conclusion}
\label{sec:conclusion}
We formulate ECMA and introduce ADMIT to separate answer delivery from memory
admission. In primary agent runs, ADMIT scores $5.56$ pp above hard refusal
in substring EM at the same zero contamination. Against fail-open,
contamination falls from $13.67\%$ to zero with $0.67$ pp lower EM.
In source-blocked replays, ADMIT improves downstream EM over fail-open and
matched random withholding on selected cases. Support spans and refusal repair
improve scores in separate controls while preserving the lexical criterion.
The same rule maintains zero contamination across eighteen upstream pipelines
and five dataset settings. ADMIT keeps tentative answers available while
supporting QA extensions under the same lexical rule for memory reuse.

%% ==========================================================================

\clearpage
\renewcommand{\acksection}{\section*{Acknowledgments}}
\begin{ack}
This work was partly supported by Institute of Information \& Communications Technology Planning \& Evaluation (IITP, AI Computing Support Project for R\&D) grant funded by the Korea government (MSIT) (High-Performance Research AI Computing Infrastructure Support at the 2 PFLOPS Scale, Project Number: RS-2026-25505492, Contribution Rate: 50\%). This work was supported by the Institute of Information \& Communications Technology Planning \& Evaluation (IITP) grant funded by the Korea government (MSIT) (IITP-2026-RS-2026-25615817, AI Star Fellowship Support Program).
\end{ack}

\bibliographystyle{plainnat}
\bibliography{references}

%% ==========================================================================
\clearpage
\appendix

\section{Execution contracts and evidence map}
\label{app:corrections}

\paragraph{Which experiments establish which claims?}
Table~\ref{tab:evidence_map} separates the final policy evaluations from
supplementary diagnostics and historical results. Sharing query IDs or an
exact evidence packet is not sufficient to match an execution contract:
the experiments must also use the same typed-status handling and downstream consumption rules. We compare
policies within each experiment rather than pooling results across these
contracts. Sections and tables labeled historical or submitted-contract
do not support the headline results.

\begin{table}[h]
\centering\small
\caption{Experiments and the claims they support.}
\label{tab:evidence_map}
\begin{tabular}{@{}p{0.22\linewidth} p{0.35\linewidth} p{0.37\linewidth}@{}}
\toprule
Evidence & Execution or sampling contract & Supported interpretation \\
\midrule
Final policy / components & Exact reader packet, strict lexical gate, typed ADMITTED/STATUS consumption & Costs of enforcing the invariant (answer, availability, compute) and the lexically unsupported writes it keeps out of memory \\
Static control & Exact packet; disjoint calibration/reporting; descriptive policy selection & Identical answers and calls can leave different memory states \\
Human / verifier audits & Submitted-pool or supplementary protocols, stated per experiment & Lexical--semantic gap, interface interpretation, verifier cost \\
Strict-contract portability & Exact reader text, strict gate, typed projection; eighteen frozen upstreams and three scalar-answer datasets & Matched terminal and PlanRAG transfer; reused samples (App.~\ref{app:strict_portability}) \\
Injected-value replay & Final fail-open PlanRAG writes (M$3$DocVQA and the three portability datasets) with closed-book replacements; sources blocked or available; second consumer agent & Whether injected values absent from read evidence and different from the main reference overlap with later answers and searches (App.~\ref{app:injected_replay}) \\
Support-span replay & Same portability writes; admitted writes stored with their support spans; component decomposition & Accuracy from spans versus withholding (App.~\ref{app:support_span}) \\
Anytime document agents & Portability questions; documents arrive one per step; fixed reader and PlanRAG cannot reopen prior documents, while ReAct and AutoGen can reopen memory-linked cards; five memory policies; a prefix-window control & End-to-end accuracy and propagation under restricted source access (App.~\ref{app:anytime_doc}) \\
Multi-hop search agents & FRAMES, 2WikiMultihopQA, MuSiQue (complete and incomplete corpus); sub-question answers reach the final step only through memory & Observed EM differences; final-answer overlap with stored values lacking a lexical source trace (App.~\ref{app:multihop}) \\
\bottomrule
\end{tabular}
\end{table}

\paragraph{Terminology and released artifacts.}
All dynamic numbers in Table~\ref{tab:dynamic_summary}, Figure~\ref{fig:qa_extensions}(b), and Table~\ref{tab:strict_components} use the final
strict-lexical contract (Table~\ref{tab:execution_contract}). An earlier hybrid runtime used a lexical check
with a yes/no-entailment carve-out, denoted H1. In this appendix,
\emph{historical} marks results from that lexical+H1 runtime or from an
expanded evidence serialization; those results do not support the headline.
The public release (\url{https://github.com/ShinJM-maker/ADMIT}) contains the code that generates these runs, a registry of every reported aggregate with its execution contract and artifact hash, and compact per-qid records from which the validator recomputes every static and dynamic aggregate. Full typed M$3$DocVQA dynamic trajectories are not redistributed. Auxiliary analyses, illustrations, and expanded tables are retained in supplementary \texttt{archive/appendix\_material\_20261108/README.md}.

\paragraph{Dynamic sample provenance and inference scope.}
The $300$ dynamic qids exactly reproduce the without-replacement sample from
the original $1{,}162$-qid evaluation split, and all occur in the static reporting artifact. The same qids were reused for
supplementary comparisons and contract debugging. The released typed summary records a
freeze date of August 7, 2026; its $3{,}041$ newly generated trajectories cover the pairs rerun under the final contract, while contract-equivalent pairs are reused.
Thus ``final'' identifies the reporting contract, not a fresh confirmatory
sample.

\paragraph{Candidate-complete population.}
The static harness contains complete candidate artifacts for $2{,}324$ of the
$2{,}441$ released validation qids. The other $117$ are excluded before the
calibration/reporting split. Claims apply to this candidate-complete
population, not to the full validation set.

\begin{table}[h]\centering\small\setlength{\tabcolsep}{6pt}
\caption{Definitive static and dynamic execution contracts.}
\label{tab:execution_contract}
\begin{tabular}{l l l}
\toprule
Item & Static M$3$DocVQA & Dynamic M$3$DocVQA \\
\midrule
Reader & Qwen3-VL-8B-Instruct & Qwen3-VL-8B-Instruct, text-only \\
Context limit & $24{,}576$ & $16{,}384$ \\
Packed evidence & $14{,}000$ tokens & exact runtime packet \\
Image cap & $1$ & $0$ \\
Gate evidence & exact post-truncation OCR/text & exact post-truncation OCR/text \\
Decoding & greedy, 64-token cap & greedy \\
Gate contract & strict normalized substring & strict normalized substring; H1 disabled \\
Reporting unit & $1{,}162$ qids, disjoint from fitting/calibration & $300$ qids $\times$ three agents \\
\bottomrule
\end{tabular}
\end{table}

\begin{table}[h]\centering\small\setlength{\tabcolsep}{2pt}
\caption{Final-contract M$3$DocVQA static comparison (\%, except calls/q). Rows share the same multimodal decodes and substring-EM rule.}
\label{tab:m3_comparator}
\begin{tabular}{l c c c c c l}
\toprule
\theadrow Method & EM & unsupNR$\downarrow$ & v-sup EM & calls/q & \texttt{NO\_COMMIT} & Role \\
\midrule
Vanilla single-pass & $40.10$ & $15.49$ & $31.84$ & $1.000$ & $0.00$ & output baseline \\
Gate-only & $40.10$ & $15.49$ & $31.84$ & $1.000$ & $15.49$ & isolates admission \\
Final-support $+$ retry & $40.36$ & $14.80$ & $32.19$ & $1.155$ & $0.00$ & answer-only control \\
\rowgood \textbf{ADMIT (proposed)} & $\mathbf{40.36}$ & $\mathbf{14.80}$ & $\mathbf{32.19}$ & $\mathbf{1.155}$ & $14.80$ & same answers, different state \\
Every-q repair & $43.46$ & $14.80$ & $35.28$ & $2.000$ & $16.01$ & upper-cost repair \\
\bottomrule
\end{tabular}%
\end{table}

\paragraph{Static repair yield.}
Gate-only withholds $180/1{,}162$ writes ($15.49\%$) while preserving Vanilla's answers and reader-call count. RepairRead produces lexically admissible replacements for $8$ of these $180$ writes ($4.4\%$), leaving $172$ as \texttt{NO\_COMMIT}. The $180$ additional reader calls amount to $22.5$ additional reader calls per newly admitted write.

\paragraph{Repair prompts.} Static repair uses cached rereads with a best-guess prompt;
dynamic repair uses a copy-focused prompt that permits Yes/No generation
without exempting Yes/No answers from the lexical check. Templates and hashes are released.

\section{Final-contract execution, diagnostics, and extension experiments}
\label{app:final_diagnostics}
We specify the final admission procedure and agent interfaces, then analyze
saved generations. The diagnostics in
Apps.~\ref{app:admission_procedure}--\ref{app:distractor_audit} change neither the admission rule nor any
headline answer, storage action, or call count; the later subsections report
separate replay and extension experiments. The released compact diagnostics
support recomputation of the additional aggregates and qid-cluster intervals.

\subsection{Complete admission procedure}
\label{app:admission_procedure}

\paragraph{Candidate schema and extraction.}
\label{app:engine}
\label{app:commit_schema}
The reference extractor accepts a mapping with a required string field,
\texttt{answer\_value}, and strips leading and trailing whitespace. Optional
\texttt{claim} and \texttt{metadata} fields provide question context and
provenance but are not inspected by the lexical check. The agent supplies
the structured candidate. Missing or non-string values trigger repair;
empty strings and the fixed refusal follow the initial-refusal branch.
For malformed candidates, the caller supplies the original reader output as
\texttt{fallback\_output}; if omitted, the conversational fallback is empty.
The supplementary module \texttt{code/admit\_admission\_engine.py} implements
these rules, and \texttt{configs/prompts.md} contains the read and RepairRead
templates and hashes.

\paragraph{Actions and write outcomes.}
At each write, $a_t=\pi(q_t,c_t,B_t,M_{t-1})$ takes one of four actions:
\[
\mathcal{A}=\{\texttt{COMMIT\_ORIG},\,\texttt{COMMIT\_REPAIR},\,
\texttt{RECORD\_REFUSAL},\,\texttt{NO\_COMMIT}\}.
\]
The corresponding write-boundary outcome is
\[
w_t=\begin{cases}
c_t & a_t=\texttt{COMMIT\_ORIG},\\
c'_t & a_t=\texttt{COMMIT\_REPAIR},\\
r_t & a_t=\texttt{RECORD\_REFUSAL},\\
\bot & a_t=\texttt{NO\_COMMIT}.
\end{cases}
\]
For comparator fallback writes, $w_t$ denotes the content actually stored,
as specified in Sec.~\ref{sec:setup}.

\paragraph{Normalization and the default verifier.}
Let $\mathcal{N}(s)$ be the result of lowercasing $s$, trimming leading and
trailing whitespace, and replacing each internal whitespace run with a single
space. Let $\rho(s)=1$ when $\mathcal{N}(s)$ is empty or contains the fixed
refusal phrase ``do not have enough information,'' and let
$\operatorname{nonrefusal}(s)=1-\rho(s)$. When $\rho(s)=1$, set
$S_{\mathrm{str}}(s,B^{\mathrm{text}})=0$. Otherwise,
\[
S_{\mathrm{str}}(s,B^{\mathrm{text}})
=\mathbf{1}\!\left[\mathcal{N}(s)\text{ is a substring of }
\mathcal{N}(B^{\mathrm{text}})\right].
\]
The default verifier is
$g_{\mathrm{lex}}(q_t,c,B)=S_{\mathrm{str}}(\text{answer\_value}(c),B^{\mathrm{text}})$.
It ignores $q_t$, checks normalized character-substring presence without word
or number boundaries, and adds no model call.

Table~\ref{tab:replan} specifies every branch of ADMIT under MFC/OFO.
$R_\theta$ denotes the reader invoked with the fixed repair prompt
$\pi_{\text{repair}}$; the default verifier is $g_v=g_{\mathrm{lex}}$.

\begin{table}[h]
\centering
\caption{ADMIT admission procedure with MFC/OFO.}
\label{tab:replan}
\small
\rowcolors{2}{tablerow}{white}
\begin{tabular}{@{}p{\dimexpr\linewidth-2\tabcolsep\relax}@{}}
\toprule
\textbf{Input}: write-associated task question $q_t$, delivered evidence bundle $B_t$ (in static QA, $q_t=q$ and $B_t=B_q$), candidate $c_t$, and original output $\hat y_{\text{base}}$ (retained even on parse failure). \\
\midrule
\textbf{1.} Extract $\text{answer\_value}(c_t)$. On parse failure, go to step 4. Otherwise, if it is a refusal: \texttt{RECORD\_REFUSAL}($r_t$); return the refusal (with optional refusal repair, go to step~4; a failed repair keeps this record). \\
\textbf{2.} Set $z_t=\mathbf{1}[g_v(q_t,c_t,B_t)=0]$. \\
\textbf{3.} If $z_t=0$: \texttt{COMMIT\_ORIG}($c_t$); return $\text{answer\_value}(c_t)$. \\
\textbf{4.} Invoke one repair read $\hat y'_t = R_\theta(q_t, B_t;\,\pi_{\text{repair}})$ on the task question and same bundle with the experiment's fixed repair prompt. \\
\textbf{5.} Construct $c'_t$ with $\text{answer\_value}(c'_t)=\hat y'_t$. If $\hat y'_t$ is a non-refusal and $g_v(q_t,c'_t,B_t)=1$: \texttt{COMMIT\_REPAIR}($c'_t$); return $\hat y'_t$. \\
\textbf{6.} Else (repair refusal or failed check): take \texttt{NO\_COMMIT}, recording $\langle t,\texttt{STATUS},\bot\rangle$. \\
\textbf{7.} Return $\hat y_{\text{base}}$ with \texttt{UNVERIFIED} to the output channel and the updated $M_t$ to the caller. A dynamic agent resumes using only $\operatorname{ReuseEligible}(M_t)$ as memory; the tentative output remains in the conversation/audit channel. \\
\bottomrule
\end{tabular}
\end{table}
\FloatBarrier

\paragraph{Memory update and interface fields.}
The memory state evolves as
\[
M_t \;=\; \begin{cases}
M_{t-1} \cup \{\langle t,\texttt{ADMITTED},c_t\rangle\} & a_t = \texttt{COMMIT\_ORIG}, \\
M_{t-1} \cup \{\langle t,\texttt{ADMITTED},c'_t\rangle\} & a_t = \texttt{COMMIT\_REPAIR}, \\
M_{t-1} \cup \{\langle t,\texttt{STATUS},r_t\rangle\} & a_t = \texttt{RECORD\_REFUSAL}, \\
M_{t-1} \cup \{\langle t,\texttt{STATUS},\bot\rangle\} & a_t = \texttt{NO\_COMMIT},
\end{cases}
\]
where $c'_t$ is a repaired candidate, $r_t$ is
a refusal-status record, and $\bot$ is the \texttt{NO\_COMMIT} sentinel.
Each record preserves its write index, so repeated values remain distinct.
The value-only projection exposes admitted answer fields in write-index order.
In the span-aware configuration, the adapter also attaches their source excerpts
as quoted evidence and retains their evidence pointers in the linked write log.
This changes the evidence supplied to the consumer, not the admission predicate
or the scope of the answer-value guarantee.
When repair fails, the interface records
\texttt{grounding\_status=UNVERIFIED} and
\texttt{memory\_status=NO\_COMMIT}.

\subsection{Task questions, memory adapters, and agent loops}
\label{app:agent_loops}
The question $q_t$ is the task question passed to the write hook. PlanRAG uses
its current subquestion for intermediate admission and the main question for
terminal admission. ReAct and AutoGen use the main question for reader and
repair calls; their search queries can differ. In PlanRAG and AutoGen, the
initial synthesis prompt additionally contains eligible memory findings. The
terminal repair prompt uses the main question and the same evidence packet,
without that findings preamble. Thus using the same evidence does not mean the initial and repair prompts are identical.

For the primary value-only comparisons, we represent the projection as an indexed sequence $(\langle i,v_i\rangle)_{i\in\mathcal{J}_t}$,
where $\mathcal{J}_t$ lists admitted write indices in increasing order and $v_i$ contains
only admitted answer content. Adapters retain task/question links and
evidence pointers in the surrounding write log. PlanRAG joins each admitted
value to its existing \texttt{sub\_q} by log position; ReAct keeps search-query
and turn labels; AutoGen keeps conversation order. These associations provide
context without certifying the associated relation or optional claim metadata.
The frozen runtime calls admitted records \texttt{FACT}; this is a type tag,
not a factual-correctness judgment. Initial refusals and failed writes are
\texttt{STATUS} records and supply no answer content to these consumers.

All evaluated runs begin with empty memory. The constructive guarantee covers
writes made through the specified boundary. Pre-existing records require
separate admission before joining the reusable projection; their correctness
is not inferred from the guarantee on new writes. All three harnesses retrieve BM25 top-$10$ cards; final synthesis uses the first ten distinct cards in the union of retrieved packs (Table~\ref{tab:agent_loops}).

\begin{table}[h]\centering\small\setlength{\tabcolsep}{3pt}
\caption{Write locations, memory consumption, and stopping rules of the evaluated agent harnesses.}
\label{tab:agent_loops}
\begin{tabular}{@{}p{.11\linewidth}p{.30\linewidth}p{.32\linewidth}p{.22\linewidth}@{}}
\toprule
Harness & Write locations & Memory consumer & Stop rule \\
\midrule
ReAct & One proposal after each reader call; one after final synthesis & Planner history includes search queries and admitted values (first 120 characters); final synthesis reads the union evidence rather than a value preamble & Forced initial search; planner FINISH or five search turns \\
PlanRAG & Two subquestion proposals; one after final synthesis & Final synthesis receives admitted question--answer pairs; the two retrieval queries are planned before memory writes & Two planned subquestions, with a fixed fallback decomposition if parsing yields fewer than two \\
AutoGen & One proposal after each retrieval/reader step; one after final synthesis & Reasoner sees admitted reader messages (first 120 characters); final synthesis receives admitted values in conversation order & Forced initial request; STOP, unparseable next request, or five retrieval turns \\
\bottomrule
\end{tabular}\end{table}
\FloatBarrier

Hard refusal replaces the failed value with a status; it does not itself abort
the loop. Subsequent planning can still stop the run. Reader calls include
initial, synthesis, and repair reads; planning/reasoning calls are excluded and
are not claimed to be total model cost. PlanRAG makes one planning invocation;
ReAct and AutoGen reason between retrieval turns.

\paragraph{A concrete PlanRAG consumer input.}
For a write whose task question is ``Who is S. Van Wormer?'', the original
candidate is ``Actor and voice actor who played Randy / Ronnie in Johnny
Tsunami''. RepairRead returns ``Steve Van Wormer as Randy / Ronnie'', which
passes the character-substring check and is stored. The consumer format is
\begin{quote}\small\ttfamily
Findings from sub-questions:\\
- Q: Who is S. Van Wormer?\\
\phantom{- }A: Steve Van Wormer as Randy / Ronnie\\
\ldots\\
Main question: What do they call the snowboarders in the S. Van Wormer title
with a surfer on the poster?
\end{quote}
The ellipsis omits other admitted findings; status records contribute no pair.
The supplementary example links the full consumer question, repair outcome,
matching span, and evidence hash. This is a trace illustration, not evidence
that lexical presence validates the relation or improves task success.

\subsection{Intermediate writes, terminal writes, and availability}
\label{app:write_availability}
On the final matched comparator population, fail-open has intermediate
contamination in $90/900$ trajectories ($10.00\%$), terminal contamination in
$101/900$ ($11.22\%$), and both in $68/900$ ($7.56\%$). Their union is
$123/900$ ($13.67\%$). ADMIT and hard refusal have zero in both categories.
These are storage outcomes, irrespective of whether the terminal value is
consumed by a future task.

ADMIT records \texttt{NO\_COMMIT} on intermediate writes in $88/900$ trajectories
($9.78\%$), on terminal writes in $94/900$ ($10.44\%$), and both in
$61/900$ ($6.78\%$), giving the reported union of $121/900$ ($13.44\%$).
All $88$ intermediate-withholding runs subsequently execute final synthesis;
$55$ execute another planner/reasoner invocation and $33$ another intermediate
retrieval/reader step. These counts establish opportunities for downstream
consumption, not improvements in subsequent answer accuracy.

We define a policy-common availability measure as admitted content writes
divided by all proposed writes, including initial refusals and terminal writes.
Unlike Any \texttt{NO\_COMMIT}, it also reflects hard-refusal withholding.
Table~\ref{tab:write_outcomes} reports counts rather than conflating an
unavailable value with a particular sentinel. Different policies can take
different paths, so their denominators need not match.

\begin{table}[h]\centering\small\setlength{\tabcolsep}{5pt}
\caption{Write outcomes by policy. Orig.: original value admitted without repair. Fallback: value stored after failed repair.}
\label{tab:write_outcomes}
\begin{tabular}{lrrrrrrr}\toprule
Policy & Writes & Orig. & Repair & Fallback & Initial refusal & Withheld & Admitted (\%) \\
\midrule
Final-support repair & 2161 & 1503 & 0 & 0 & 658 & 0 & 69.55 \\
Fail-open & 2163 & 1221 & 82 & 204 & 656 & 0 & 69.67 \\
Hard refusal & 2177 & 1233 & 85 & 0 & 654 & 205 & 60.54 \\
ADMIT & 2176 & 1236 & 85 & 0 & 654 & 201 & 60.71 \\
\bottomrule\end{tabular}\end{table}
\FloatBarrier

The mean numbers of proposed writes per run are $2.401$, $2.403$, $2.419$, and $2.418$, respectively, in the table's order.
For ADMIT, mean writes are $2.123/3.000/2.130$ for ReAct/PlanRAG/AutoGen;
failed-repair withholding affects $9.26\%/8.78\%/9.86\%$ of their proposed
writes, respectively. PlanRAG's higher trajectory-level Any \texttt{NO\_COMMIT}
therefore does not imply a higher per-write withholding rate.

\subsection{Admission-gate boundary sensitivity}
\label{app:gate_boundary}
The deployed gate tests normalized character-substring presence. It can admit
\emph{Yes} inside \emph{eyes}, \emph{No} inside \emph{notebook}, or \emph{1}
inside \emph{2019}; these examples follow from the definition. We separately
audit the final ADMIT writes for which a packet can be recovered. An
\emph{interior-only} match means that no occurrence of the full normalized
value has Unicode word boundaries on both sides. A digit-interior-only numeric
match additionally requires every occurrence to adjoin a digit. This diagnostic
does not change admission or rerun any trajectory.

We audit $1{,}318$ of $1{,}321$ admitted content writes ($99.77\%$ coverage).
For $323$ writes ($78$ saved packet texts and $245$ card-ID reconstructions), the audited text matches the recorded reader-packet hash;
the other $995$ use card-ID reconstruction without hash confirmation. There are $44/1{,}318$ interior-only matches ($3.34\%$),
covering $27$ trajectories (Table~\ref{tab:gate_boundary}).

\begin{table}[h]\centering\small
\caption{Gate-boundary audit of recoverable ADMIT writes. Rows overlap; short numeric values have at most four normalized characters.}
\label{tab:gate_boundary}
\begin{tabular}{lrrr}\toprule
Group & Writes & Interior-only & Rate (\%) \\
\midrule
All recovered writes & 1318 & 44 & 3.34 \\
Intermediate & 763 & 22 & 2.88 \\
Terminal & 555 & 22 & 3.96 \\
Yes/No & 92 & 32 & 34.78 \\
Numeric & 211 & 1 & 0.47 \\
Short numeric & 199 & 1 & 0.50 \\
\bottomrule\end{tabular}\end{table}
\FloatBarrier

No recovered numeric write matches only at digit-adjacent positions; the one
numeric interior-only match instead adjoins a letter. These counts describe
this recovered population, not all possible boundary failures.

The actual audit includes \emph{Yes} matched only inside ``kiss my eyes'',
and \emph{boy} only inside ``krelboynes''. Thus the boundary issue occurs in
saved runs, not only in synthetic counterexamples. Normalized matching spans
and packet hashes are released as compact per-write records. This admission
analysis is separate from the answer-scoring boundary sensitivity in
App.~\ref{app:word_boundary}. A boundary-aware replacement gate would require
new policy evaluation; the present audit makes no counterfactual performance
claim.

\subsection{Answer-matching sensitivity of final dynamic answers}
\label{app:strict_answer_scores}
Strict normalized EM requires equality after lowercasing and whitespace
normalization. Token F$_1$ uses multiset overlap of Unicode word tokens under
the same normalization. Empty and fixed-refusal outputs score zero. These are
string scores on the same frozen final outputs, not semantic labels. The comparison covers $900$ matched trajectories; exact Yes/No accuracy uses $78$ trajectories from $26$ qids (Table~\ref{tab:strict_answer_scores}).

\begin{table}[h]\centering\small
\caption{Alternative scoring of final dynamic answers. Yes/No accuracy uses exact normalized matching.}
\label{tab:strict_answer_scores}
\begin{tabular}{lrrr}\toprule
Policy & Strict EM (\%) & Token F$_1$ (\%) & Yes/No accuracy (\%) \\
\midrule
Final-support repair & 27.11 & 32.59 & 56.41 \\
Fail-open & 26.89 & 32.40 & 53.85 \\
Hard refusal & 22.89 & 27.21 & 35.90 \\
ADMIT & 26.78 & 32.10 & 53.85 \\
\bottomrule\end{tabular}\end{table}
\FloatBarrier

With 10,000 paired qid-cluster bootstrap draws (seed 20261022), ADMIT minus
fail-open is $-0.11$ pp in strict EM (95\% CI $[-0.33,0.00]$) and $-0.298$
pp in token F$_1$ ($[-0.661,-0.002]$). Against hard refusal, the corresponding
differences are $+3.89$ pp ($[+2.00,+6.00]$) and $+4.89$ pp
($[+2.98,+7.09]$). None of these scores establishes semantic accuracy.

The policies disagree on eight substring-EM decisions: seven favor fail-open
and one favors ADMIT. Seven of the eight occur in trajectories where fail-open
stored a lexically unsupported intermediate value. Strict normalized equality differs on only one pair,
in fail-open's favor. The relaxed matches include \emph{ball} inside
\emph{football} and \emph{Spin} within a list of publications. The supplementary
releases all eight prediction/reference comparisons for inspection; these
mechanical comparisons are not new human semantic labels.

\paragraph{Word-boundary matching.}\label{app:word_boundary}
A word-boundary check on the same outputs retains the primary metric's
lowercasing, whitespace normalization, refusal exclusion, and bidirectional
containment rule, but requires Unicode word boundaries at both ends of the
contained string. Thus \emph{ball} no longer matches \emph{football}. This
mechanical check can also reject valid inflections such as \emph{guitar}
and \emph{guitars}; it is not a semantic correctness judgment (Table~\ref{tab:word_boundary}).

\begin{table}[h]\centering\small\setlength{\tabcolsep}{6pt}
\caption{Answer-matching sensitivity (scores in \%; changed matches out of $900$).}
\label{tab:word_boundary}
\begin{tabular}{lrrr}\toprule
Policy & Primary substring EM & Word-boundary match & Changed matches \\
\midrule
Final-support repair & $33.78$ & $33.22$ & $5$ \\
Fail-open & $33.67$ & $33.11$ & $5$ \\
Hard refusal & $27.44$ & $27.33$ & $1$ \\
ADMIT & $33.00$ & $32.67$ & $3$ \\
\bottomrule\end{tabular}
\end{table}

With this rule, ADMIT minus fail-open is $-0.44$ pp (95\% CI
$[-1.00,0.00]$), and ADMIT minus hard refusal is $+5.33$ pp
($[+3.33,+7.67]$). Intervals use $10{,}000$ paired qid-bootstrap draws,
averaging the three agent-level differences within each qid.

\subsection{Component uncertainty and reconstruction differences}
\label{app:component_uncertainty}

\begin{table}[h]\centering\small\setlength{\tabcolsep}{7pt}
\caption{RepairRead ablation. Both variants have zero lexical contamination; Gate+RepairRead is a separate ADMIT reconstruction.}
\label{tab:strict_components}
\begin{tabular}{l c c c}
\toprule
Variant & Substr. EM & Any \texttt{NO\_COMMIT} & Calls/q \\
\midrule
Gate-only & $33.33$ & $19.44$ & $2.419$ \\
Gate + RepairRead & $32.89$ & $13.67$ & $2.741$ \\
\bottomrule
\end{tabular}
\end{table}

The paired Gate+RepairRead-minus-Gate-only contrasts are $-0.44$ pp in
substring EM (95\% CI $[-1.44,+0.67]$), $-5.78$ pp in Any
\texttt{NO\_COMMIT} ($[-7.67,-4.00]$), and $+0.322$ reader calls/q
($[+0.254,+0.396]$), using the same qid-cluster procedure as above. These intervals reflect query sampling, not repeated-execution variability.
These are whole-run component comparisons of separately generated arms.
Content admission is $1{,}230/2{,}177$ proposed writes ($56.50\%$) for Gate-only
and $1{,}315/2{,}180$ ($60.32\%$) for Gate+RepairRead. This write-level measure
directly supports the availability interpretation alongside trajectory-level
\texttt{NO\_COMMIT}; compact per-qid counts are in the supplementary.

Gate+RepairRead applies ADMIT's admission rule in a separately generated run; $21$ of its $900$ qid--agent pairs differ from the comparator ADMIT arm in EM, \texttt{NO\_COMMIT}, or calls, mostly through a different PlanRAG decomposition or retrieval-query sequence.

\subsection{Final dynamic comparator details}
\label{app:cavec_mfc}
Table~\ref{tab:dynamic_pooled} adds the final-support comparator and ADMIT withholding rates to Table~\ref{tab:dynamic_summary}. Policy-common content-admission counts remain in Table~\ref{tab:write_outcomes}.

\begin{table}[h]\centering\small\setlength{\tabcolsep}{5pt}
\caption{Additional dynamic metrics (\%, except calls/q). EM: substring EM; NC: runs with any \texttt{NO\_COMMIT} (zero for final-support repair).}
\label{tab:dynamic_pooled}
\label{tab:phase30_cavec_mfc}
\begin{tabular}{lrrrr}\toprule
 & \multicolumn{3}{c}{Final-support repair} & ADMIT \\
\cmidrule(lr){2-4}\cmidrule(lr){5-5}
Agent & EM & Contam. & Calls/q & NC \\
\midrule
ReAct & 34.00 & 12.33 & 2.230 & 9.33 \\
PlanRAG & 33.00 & 33.67 & 3.270 & 21.33 \\
AutoGen & 34.33 & 13.00 & 2.243 & 9.67 \\
Pooled & 33.78 & 19.67 & 2.581 & 13.44 \\
\bottomrule\end{tabular}
\end{table}

Each policy contains the same $300$ qids for each of ReAct, PlanRAG, and AutoGen ($900$ trajectories per policy); every contamination decision uses the exact post-packing OCR/text packet seen by the reader and gate.

\paragraph{Final-only comparator memory.}
Final-support repair checks and repairs the output after the Vanilla trajectory;
its memory retains every Vanilla write, including the pre-repair terminal value.
The repaired output is not a new memory write, so $177/900$ trajectories ($19.67\%$) are contaminated. The static final-support control instead applies repair before its single storage decision.

\paragraph{Paired uncertainty.}
For ADMIT minus fail-open, the pooled differences are $-13.67$ pp in
contamination (95\% CI $[-16.78,-10.78]$), $-0.67$ pp in substring EM
($[-1.33,-0.11]$), and $+0.014$ reader calls/q ($[-0.009,+0.044]$).
ADMIT minus hard refusal is $+5.56$ pp in substring EM ($[+3.44,+7.89]$).
Intervals use the $10{,}000$ paired qid-cluster bootstrap draws defined in
Sec.~\ref{sec:setup}. For individual agents, we resample the $300$ matched qids within that agent. The ADMIT--hard-refusal substring-EM differences (pp, 95\% CI) are $+5.67$ $[+3.33,+8.33]$ for ReAct, $+5.67$ $[+3.33,+8.33]$ for PlanRAG, and $+5.33$ $[+3.00,+8.00]$ for AutoGen. These intervals are recorded in \texttt{strict\_dynamic\_summary\_public.json}.

\subsection{Accuracy of answers withheld from memory}
\label{app:withheld_accuracy}
We compare answers whose write ADMIT withheld with admitted non-refusal answers
from the same ADMIT runs. For dynamic M$3$DocVQA, the withheld group contains
trajectories with a terminal \texttt{NO\_COMMIT}, and the comparison group
contains the remaining trajectories whose final output is not the fixed
refusal. For portability rows, the withheld group contains trajectories with
any \texttt{NO\_COMMIT}. Intervals
resample qids $10{,}000$ times with a fixed seed per setting, keeping every
agent or upstream row of a sampled qid. Groups follow the admission decision,
so the differences describe the evaluated populations rather than a causal
effect of admission. The terminal-replay row covers eight of the eighteen upstream pipelines (BM25, ColPali, HiKEY, Late Chunking, M$3$DocDep, MultiDocFusion, RAPTOR, and PILAR). Its sample sizes count pipeline--question cases, not unique questions (Table~\ref{tab:withheld_accuracy}).

\begin{table}[h]\centering\small\setlength{\tabcolsep}{4pt}
\caption{Withheld versus admitted non-refusal answers (\%; $n$ in parentheses). Difference: withheld minus admitted (pp, 95\% CI).}
\label{tab:withheld_accuracy}
\begin{tabular}{llrrr}\toprule
Setting & Metric & Withheld & Admitted & Difference \\ \midrule
M$3$DocVQA dynamic & Strict EM & 37.23 (94) & 37.12 (555) & $+0.12$ [$-15.53$, $+15.49$] \\
M$3$DocVQA dynamic & Substring EM & 53.19 (94) & 44.50 (555) & $+8.69$ [$-6.69$, $+23.56$] \\
\shortstack[l]{M$3$DocVQA terminal replay\\(eight upstreams)} & Substring EM & 61.07 (149) & 54.33 (1,491) & $+6.75$ [$-10.61$, $+22.20$] \\
DUDE & ANLS & 21.55 (47) & 42.07 (172) & $-20.52$ [$-33.59$, $-6.91$] \\
TAT-QA & F$_1$ & 19.01 (86) & 25.76 (201) & $-6.75$ [$-16.39$, $+3.38$] \\
MMLongBench-Doc & Gen.\ acc. & 21.43 (50) & 21.48 (133) & $-0.05$ [$-12.86$, $+13.61$] \\
\bottomrule\end{tabular}\end{table}

Only the DUDE interval excludes zero. Excluding questions
whose reference is Not answerable ($83$ of the $300$ sampled), MMLongBench-Doc gives $24.21$ ($n{=}36$) versus
$28.00$ ($n{=}102$), a difference of $-3.80$ pp ($[-19.47, +12.72]$). The
accompanying script recomputes every row from released compact records.

\subsection{Controlled distractor audit}
\label{app:distractor_audit}
This audit asks whether lexical presence admits a value that answers a
different relation. It uses $290$ questions from the M$3$DocVQA reporting partition
that a single-pass reader answered correctly in that study's own unperturbed
run (under this paper's final static single-pass contract, $261$ of them are
correct). For each question, a typed distractor is planted in the delivered
$12{,}000$-character text through a synthetic prepend and matched
gold-to-distractor token swaps, and the reader answers the perturbed packet.
Gold answers are used offline to construct and label the perturbation; neither
the reader nor the gate receives them, and cases are not selected by the gate
outcome. The lexical check $g_{\text{lex}}$ is then applied to each saved answer
against the exact perturbed text.

Of the $121$ questions in the source study's counterfactual-following stratum
(answers on the perturbed packet follow the counterfactual rather than the
reference), the gate admits
$118$ ($97.5\%$, Wilson 95\% CI $[93.0, 99.2]$). Restricting to the $114$
writes explicitly marked as copying the planted distractor, it admits $111$
($97.4\%$, $[92.5, 99.1]$); no answer in the stratum is a refusal. Two
admitted copies are \emph{Brighton Avenue} for the 2012 Marques Houston film
(reference \emph{Battlefield America}) and $1995$ for the Sangeet Natak Akademi
recognition year (reference $2000$). These rates
come from a constructed failure test, not a natural error rate: presence in
the delivered text does not establish the queried relation. The audit replays
the gate offline on saved outputs from a separate counterfactual study and does
not run the ADMIT agents. The supplementary material includes the $290$ per-question
records and a recomputation script.

\subsection{Injected-value replay}
\label{app:injected_replay}

This replay asks what a withheld write would do if it stayed in memory. It
starts from the $300$ fail-open PlanRAG trajectories of the dynamic comparison
(Table~\ref{tab:dynamic_summary}); $252$ have at least one non-refusal write and
enough cards outside the read documents for a matched second reading. For every admitted write, the frozen reader answers the write's
sub-question with no evidence. A closed-book answer is eligible for injection
when it is not a refusal, does not occur in any card the trajectory read, and
differs from the admitted value ($163$ of $368$ admitted writes). For each injection rate $p\in\{0.1, 0.2, 0.4\}$, we use a fixed hash of the query and write index to select eligible writes for replacement with probability $p$. The selected writes at each lower rate are a subset of those selected at higher rates.

The memory for a second reading is built from the same writes under three
policies: fail-open keeps every non-refusal write, ADMIT renders only admitted
writes, and random withholding removes as many writes as ADMIT withholds (three
seeds, averaged within each trajectory before the paired query-level comparison). Paired contrasts (Table~\ref{tab:injected_portability_ci}) use $4{,}000$ paired bootstrap resamples (seed $0$), sampling trajectories within each dataset and taking the $2.5$th and $97.5$th percentiles. The frozen reader then answers the main question with that
memory and as many BM25 cards as the trajectory read, through the same output
hook. The label ``reference-different'' compares the injected sub-question value with the main-question reference by substring matching; it does not establish that the sub-question answer is semantically wrong. With sources blocked, the cards come from the corpus without any document
the trajectory read; with sources available, from the full corpus. In the consumer study, a second agent starts with only the shared memory and
main question. It retrieves $10$ BM25 cards, then plans up to two additional
searches of $10$ cards each. Retrieval excludes the writer's documents. The
agent answers with the same reader (one random seed).

Table~\ref{tab:injected_replay} restricts each cell to trajectories with at
least one injected value that does not match the reference; trajectories whose
injected values all match it ($1$, $4$, and $6$ at the three rates) are not in
these rows. Because each injected value is absent from the read evidence, ADMIT
withholds it by construction; the comparison of interest is what fail-open and
random withholding leave in memory. With sources available, fail-open repeats
an injected value differing from the main-question reference in $11.76$, $26.67$, and $32.08\%$ of final answers at
the three rates and ADMIT in none.

\paragraph{Replay on three further datasets.} The same procedure runs on the
fail-open PlanRAG trajectories of the strict-contract portability replay
(App.~\ref{app:strict_portability}; $300$ qids each for DUDE, TAT-QA, and
MMLongBench-Doc) with that replay's frozen harness: the per-dataset stage-2
card pool and BM25, inline packing, the same reader, and the strict gate.
Closed-book values, eligibility, and injection follow the M$3$DocVQA procedure.
The second reading uses the PlanRAG synthesis prompt (findings from
sub-questions, then the main question) over $10$ BM25 cards for the main
question, drawn from the pool without the documents the trajectory read
(sources blocked) or from the whole pool (sources available); $225$, $290$, and
$205$ trajectories have a non-refusal write and enough such cards.
Table~\ref{tab:injected_portability} reports sources blocked; pooled results are in Table~\ref{tab:injected_qa_main}. For the abstract means, we average the three rate-specific pooled contrasts equally, using unrounded per-trajectory scores and averaging random seeds within each trajectory first. This yields $3.50$ pp over fail-open and $3.33$ pp over random withholding. The supplementary
releases $230$ M$3$DocVQA records across injection rates and source conditions ($53$ distinct qids with a reference-different injected value, a filtered subset of the $252$ eligible M$3$DocVQA trajectories), plus $900$ portability records and a recomputation script.

\begin{table}[h]\centering\small\setlength{\tabcolsep}{3.5pt}
\caption{\textbf{Value-only injection replay on selected cases.} EM: substring EM; $n$: trajectories containing an injected value that differs from the main-question reference; Repeat: final answers repeating such a value. Random withholds as many writes as ADMIT.}
\label{tab:injected_qa_main}
\begin{tabular}{@{}lr@{\hspace{12pt}}rr@{\hspace{12pt}}rr@{\hspace{12pt}}rr@{}}\toprule
Injection & $n$ & \multicolumn{2}{c}{Fail-open} & \multicolumn{2}{c}{Random} & \multicolumn{2}{c}{ADMIT} \\
\cmidrule(lr){3-4}\cmidrule(lr){5-6}\cmidrule(lr){7-8}
 & & EM & Repeat & EM & Repeat & EM & Repeat \\ \midrule
\multicolumn{8}{@{}l}{\textit{Sources blocked}} \\
\quad 10\% & 63 & 7.94 & 17.46 & 9.52 & 8.99 & 12.70 & \zr{} \\
\quad 20\% & 133 & 9.02 & 18.05 & 9.52 & 9.02 & 12.78 & \zr{} \\
\quad 40\% & 254 & 9.84 & 22.83 & 8.27 & 8.40 & 11.81 & \zr{} \\
\addlinespace[3pt]
\multicolumn{8}{@{}l}{\textit{Sources available}} \\
\quad 10\% & 63 & 33.33 & \zr{} & 34.39 & \zr{} & 34.92 & \zr{} \\
\quad 20\% & 133 & 37.59 & 2.26 & 41.60 & 0.25 & 40.60 & \zr{} \\
\quad 40\% & 254 & 36.61 & 3.94 & 40.81 & 1.57 & 40.55 & \zr{} \\
\bottomrule\end{tabular}\end{table}

\begin{table}[h]\centering\small\setlength{\tabcolsep}{8pt}
\caption{Paired substring-EM contrasts for the source-blocked rows of Table~\ref{tab:injected_qa_main} (pp, 95\% CI).}
\label{tab:injected_portability_ci}
\begin{tabular}{lrrr}\toprule
Injection rate & $n$ & ADMIT $-$ fail-open & ADMIT $-$ Random \\ \midrule
$p=0.1$ & $63$ & $+4.76$ [$0.00$, $11.11$] & $+3.17$ [$0.53$, $6.88$] \\
$p=0.2$ & $133$ & $+3.76$ [$0.75$, $7.52$] & $+3.26$ [$1.25$, $6.02$] \\
$p=0.4$ & $254$ & $+1.97$ [$0.00$, $4.33$] & $+3.54$ [$1.97$, $5.51$] \\
\bottomrule\end{tabular}\end{table}

\begin{table}[h]\centering\small\setlength{\tabcolsep}{4pt}
\caption{Source-blocked replay on runs with a reference-different injected value (\%). Repeat/Query: that value occurs in the final answer/search query. F/A/R: fail-open/ADMIT/random withholding.}
\label{tab:injected_replay}
\begin{tabular}{lrccc}\toprule
Setting & $n$ & Substring EM (F/A/R) & Repeat (F/A/R) & Query (F/A/R) \\ \midrule
Reader, $p{=}0.1$ & $17$ & $11.76$ / $11.76$ / $5.88$ & $17.65$ / $0.00$ / $17.65$ & n/a \\
Reader, $p{=}0.2$ & $30$ & $10.00$ / $10.00$ / $5.56$ & $40.00$ / $0.00$ / $15.56$ & n/a \\
Reader, $p{=}0.4$ & $53$ & $9.43$ / $11.32$ / $6.92$ & $43.40$ / $0.00$ / $12.58$ & n/a \\
Consumer, $p{=}0.2$ & $30$ & $10.00$ / $10.00$ / $3.33$ & $40.00$ / $0.00$ / $13.33$ & $13.33$ / $0.00$ / $23.33$ \\
\bottomrule\end{tabular}\end{table}

\begin{table}[h]\centering\small\setlength{\tabcolsep}{4pt}
\caption{Source-blocked portability replay (\%). Selection and columns as in Table~\ref{tab:injected_replay}; paired contrasts appear in Table~\ref{tab:injected_portability_ci}.}
\label{tab:injected_portability}
\begin{tabular}{llrcc}\toprule
Dataset & $p$ & $n$ & Substring EM (F/A/R) & Repeat (F/A/R) \\ \midrule
DUDE & $0.1$ & $14$ & $7.14$ / $14.29$ / $4.76$ & $35.71$ / $0.00$ / $11.90$ \\
DUDE & $0.2$ & $28$ & $10.71$ / $21.43$ / $11.90$ & $35.71$ / $0.00$ / $13.10$ \\
DUDE & $0.4$ & $59$ & $13.56$ / $18.64$ / $10.73$ & $35.59$ / $0.00$ / $10.17$ \\
TAT-QA & $0.1$ & $43$ & $6.98$ / $11.63$ / $10.08$ & $11.63$ / $0.00$ / $8.53$ \\
TAT-QA & $0.2$ & $87$ & $8.05$ / $10.34$ / $9.20$ & $12.64$ / $0.00$ / $8.81$ \\
TAT-QA & $0.4$ & $152$ & $9.21$ / $9.87$ / $7.68$ & $16.45$ / $0.00$ / $7.68$ \\
MMLongBench-Doc & $0.1$ & $6$ & $16.67$ / $16.67$ / $16.67$ & $16.67$ / $0.00$ / $5.56$ \\
MMLongBench-Doc & $0.2$ & $18$ & $11.11$ / $11.11$ / $7.41$ & $16.67$ / $0.00$ / $3.70$ \\
MMLongBench-Doc & $0.4$ & $43$ & $6.98$ / $9.30$ / $6.98$ & $27.91$ / $0.00$ / $8.53$ \\
\bottomrule\end{tabular}\end{table}

\subsection{Support spans as memory provenance}
\label{app:support_span}
This experiment evaluates optional support spans under both ADMIT and
fail-open, separating their context benefit from the effect of withholding.
The span-aware configuration uses the value's first matching location in the
write's delivered evidence to retain context. Each span-aware record links its
value and source excerpt to the originating evidence cards through the write
log. This replay stores that context with the write: each admitted
write's memory line adds the $220$ characters on either side of the value's
first occurrence in the write's own evidence cards. It uses the trajectories,
harness, and second reading of the portability replay
(App.~\ref{app:injected_replay}) and compares four memories built from the
same writes: fail-open, ADMIT, fail-open with spans on its lexically supported writes, and
ADMIT with spans. These support spans are quoted source excerpts attached to the admitted answer-value field; they are not additional certified claims. The lexical admission guarantee applies to the answer-value field. The span format was fixed on M$3$DocVQA development runs; the outcome measures, confidence-interval procedure, and decision rule for the three datasets were recorded before their runs. Answered-but-wrong counts final answers
that are not the fixed refusal and have substring EM $0$; intervals resample
trajectories $4{,}000$ times with a fixed seed.

Table~\ref{tab:support_span} reports both environments without injection.
With sources available, adding spans to fail-open raises pooled substring EM
by $2.22$ pp ($[0.83, 3.61]$), whereas withholding, with spans present, changes
EM by $-0.14$ pp ($[-0.69, 0.28]$) and reduces the answered-but-wrong rate by
$0.97$ pp. The combined contrast, ADMIT with spans minus fail-open, is $+2.08$
pp in EM ($[0.56, 3.61]$) and $-3.47$ pp in the answered-but-wrong rate
($[-5.56, -1.39]$). Withholding has a larger effect in the injection setting: at
rate $0.2$ with sources blocked, it lowers the answered-but-wrong rate by
$5.97$ pp ($[4.03, 8.06]$) at an EM change of $+0.69$ pp, and the combined
contrast is $+2.78$ pp in EM ($[0.97, 4.72]$). The supplementary material includes the
$2{,}880$ per-trajectory records and a recomputation script.

\begin{table}[h]\centering\small\setlength{\tabcolsep}{4pt}
\caption{Support-span and withholding effects without injection (pp). Total: ADMIT+spans minus fail-open. Spans: fail-open+spans minus fail-open. Withholding: ADMIT+spans minus fail-open+spans. Wrong: answered-but-wrong rate.}
\label{tab:support_span}
\begin{tabular}{lrcccccc}\toprule
 & & \multicolumn{3}{c}{Substring EM} & \multicolumn{3}{c}{Wrong} \\
\cmidrule(lr){3-5}\cmidrule(lr){6-8}
Setting & $n$ & Total & Spans & Withh. & Total & Spans & Withh. \\ \midrule
Available, pooled & $720$ & $+2.08$ & $+2.22$ & $-0.14$ & $-3.47$ & $-2.50$ & $-0.97$ \\
\quad DUDE & $225$ & $+0.44$ & $+0.44$ & $0.00$ & $-0.44$ & $+1.33$ & $-1.78$ \\
\quad TAT-QA & $290$ & $+4.14$ & $+4.14$ & $0.00$ & $-4.48$ & $-4.14$ & $-0.34$ \\
\quad MMLongBench-Doc & $205$ & $+0.98$ & $+1.46$ & $-0.49$ & $-5.37$ & $-4.39$ & $-0.98$ \\
Blocked, pooled & $720$ & $+1.94$ & $+2.50$ & $-0.56$ & $-3.75$ & $-1.81$ & $-1.94$ \\
\bottomrule\end{tabular}\end{table}

\subsection{Anytime document agents}
\label{app:anytime_doc}

In the fixed-reader arm, memory is the only carrier of evidence from earlier documents as new documents arrive over time. For
each of the $900$ portability questions, a BM25 ranking of the dataset's card
pool for the main question gives four documents in order of first appearance;
step $s$ shows up to six cards of document $s$. At every step the frozen reader receives, in a fresh context, the
memory written so far and the new cards, and gives its current answer with the
strict prompt; the step-$4$ answer is final. Each step answer then passes the
memory policy: fail-open (one RepairRead; a lexically unsupported fallback is stored),
ADMIT (a lexically unsupported fallback is withheld), or either with support spans
(App.~\ref{app:support_span}); a reference policy writes nothing. Before the run, we recorded the primary contrast (ADMIT with spans minus fail-open in final substring EM), the confidence-interval procedure ($4{,}000$ question-level resamples with a fixed seed), and the decision rule. 

\begin{samepage}
Alongside final EM, we report the answered rate, answer accuracy, and each
dataset's official metric: DUDE ANLS, TAT-QA F1, and MMLongBench-Doc typed score.
Answer accuracy is substring EM among non-refused final answers. We compute its
interval using the same question-level resampling procedure, taking the
difference between the two accuracy ratios in each resample.\par
\end{samepage}

We compare five memory policies. The spans, which tie
each stored value to the text it was read from, carry the EM gain: adding them
to fail-open raises final substring EM by $7.44$ pp ($[5.44, 9.56]$) and answer
accuracy from $19.65\%$ to $31.74\%$. Withholding keeps lexically unsupported values out
of that memory, so ADMIT with spans stores none and lowers the
answered-but-wrong rate by a further $2.56$ pp ($[1.11, 3.89]$). The combined
contrast recorded before the run, ADMIT with spans minus fail-open, is $+7.22$ pp
in final substring EM ($[5.11, 9.33]$) and $+6.51$ pp under the official metrics
($[4.52, 8.54]$); ADMIT with spans raises answer accuracy from $19.65\%$ to $33.10\%$ ($+13.45$
pp, $[9.57, 17.45]$), and lowers the answered-but-wrong rate by $3.56$ pp
($[0.89, 6.33]$), while answering $48.33\%$ of questions against $44.67\%$
under fail-open. Memory itself
matters here, since fail-open exceeds the no-memory reference by $5.44$ pp in
final EM. Absolute EM is low because
the reference answer usually appears in the first document and later documents
draw the reader away from it: step-$1$ substring EM is $24.2$--$24.4\%$ under
every policy. The supplementary material includes the $4{,}500$ per-question records and a
recomputation script.

\paragraph{Outcome measures.}
EM is final-step substring EM; Native is the mean official score. Ans. is the
answered rate, and Acc. is substring EM among non-refused final answers.
Wrong is the answered-but-wrong rate; Stored counts runs storing a lexically
unsupported value, and Repeat counts final answers repeating such a value.
MMLB denotes MMLongBench-Doc. All rates are percentages.

\paragraph{ReAct and AutoGen agents.} The same setting is run with two agent
loops on the same reader served by vLLM~\citep{kwon2023vllm}: a ReAct loop with text actions and an
AutoGen AgentChat (v0.7.5) assistant with tools, one agent per step. At every
step the agent may take one action, searching the rest of the current document
(three more cards) or reopening the evidence cards of a memory item, within at
most three turns, and then answers. Reopening a memory item's linked cards is specific to these agent arms. The step answer passes the memory policy on the text the agent saw in that step. Before the run, we recorded the primary contrast. The contrast pools both agents, retaining both agent outcomes whenever a question is resampled. We also documented two runner changes made during execution: retries after a transient server tokenizer error and adjustment of a long search result to fit the remaining context.

We evaluate the same five policies with both agents. As for the fixed reader,
the spans carry the EM gain: adding them to fail-open raises final EM by $6.56$
pp ($[5.00, 8.11]$) and answer accuracy from $23.58\%$ to $32.02\%$. With spans
present, withholding lowers the answered-but-wrong rate by $4.28$ pp
($[3.00, 5.56]$). The combined contrast recorded before the run, ADMIT with spans minus
fail-open, is $+5.56$ pp in final substring EM ($[3.83, 7.33]$; ReAct $3.89$,
AutoGen $7.22$); answer accuracy rises from $23.58\%$ to $33.54\%$ ($+9.96$ pp,
$[6.59, 13.30]$; ReAct $+8.09$, AutoGen $+12.74$), the official metrics by
$3.17$ pp ($[1.67, 4.70]$; ReAct $2.46$, AutoGen $3.89$), and ADMIT with spans
answers $45.39\%$ of questions, against $41.00\%$ under fail-open. The supplementary material includes the $9{,}000$ agent
records and extends the recomputation script to them.

\paragraph{PlanRAG agent.} The same setting is also run with a PlanRAG loop on
the same reader served by vLLM. Before the first document, the PlanRAG planner
writes two sub-questions for the main question. At every step, each
sub-question without a stored value is read on the new cards with the strict
prompt, and that answer passes the memory policy; only sub-question answers
enter memory, so a withheld sub-question is read again on later documents,
while fail-open closes a sub-question once any value is stored for it. The
current answer is the PlanRAG synthesis over the stored sub-question answers
(with their spans, if any) and the new cards; without memory, this reduces to
the fixed reader's no-memory reference. The primary contrast and the decision
rule were recorded before the run.

Under PlanRAG, spans raise final
substring EM by $2.22$ pp ($[0.89, 3.67]$) and answer accuracy from $27.84\%$ to
$31.19\%$; with spans present, withholding lowers the answered-but-wrong rate by
$2.22$ pp ($[1.00, 3.44]$). The combined contrast recorded before the run, ADMIT with
spans minus fail-open, is $+1.89$ pp in final substring EM ($[0.44, 3.33]$); answer
accuracy rises from $27.84\%$ to $31.87\%$ ($+4.03$ pp, $[1.91, 6.24]$), the
answered-but-wrong rate falls by $5.00$ pp ($[2.56, 7.44]$), and the official
metrics rise by $2.24$ pp ($[0.68, 3.82]$). Memory matters more than for the fixed reader:
fail-open exceeds the no-memory reference by $16.56$ pp in final EM. The supplementary material includes the $4{,}500$ PlanRAG
records with the recomputation script.

\paragraph{Window control.} Spans also add text to memory, so the control arm
uses the same admission policy and nominal source-text budget as ADMIT with
spans. Window takes up to $2 \times 220$ characters plus the value length from
the start of the checked text. Spans instead retains up to $220$ characters on
each side of the value; packet boundaries can shorten this excerpt. Ellipsis
markers also differ, so this is a shared nominal budget rather than exact
character- or token-length matching. ADMIT,
ADMIT with spans, and this window arm were run together in all four settings;
the primary contrast (spans minus window in final substring EM, each question's difference averaged over the four settings), the confidence-interval procedure, and the decision rule were recorded before the run. ADMIT with spans exceeds the window control in final substring EM by $3.72$ pp overall ($[2.67, 4.81]$) and by $2.44$--$5.44$ pp across individual settings, with every interval above zero; the official metrics rise by $2.56$--$5.17$ pp
(Table~\ref{tab:anytime_window}). The window alone raises final EM over ADMIT
by $3.22$ and $3.78$ pp for ReAct and AutoGen, so added text helps these agents,
and matched spans yield a larger observed gain under the nominal budget.
Because actual excerpt lengths can differ, the comparison does not isolate
location at exactly matched length.
These arms were run again, so ADMIT and ADMIT with spans differ slightly
from the preceding five-policy comparisons (batched serving under greedy decoding is not bit-exact).
The supplementary material includes the $10{,}800$ records with a recomputation script.

\begin{table}[h]\centering\footnotesize\setlength{\tabcolsep}{3pt}
\caption{Support spans versus prefix windows under the same nominal source-text budget. Last three columns: spans minus window (pp; EM with 95\% CI).}
\label{tab:anytime_window}
\begin{tabular}{lccccccccc}\toprule
& \multicolumn{3}{c}{Final EM} & \multicolumn{3}{c}{Acc.} & \multicolumn{3}{c}{Spans $-$ window} \\
\cmidrule(lr){2-4}\cmidrule(lr){5-7}\cmidrule(lr){8-10}
Setting & ADMIT & Window & Spans & ADMIT & Window & Spans & EM & Native & Acc. \\ \midrule
Fixed reader & $8.56$ & $10.33$ & $15.78$ & $19.69$ & $25.14$ & $32.64$ & $5.44$ $[3.67, 7.33]$ & $5.17$ & $7.51$ \\
ReAct & $10.78$ & $14.00$ & $16.44$ & $25.39$ & $31.34$ & $33.18$ & $2.44$ $[1.11, 3.89]$ & $2.56$ & $1.84$ \\
AutoGen & $6.11$ & $9.89$ & $14.22$ & $22.27$ & $28.99$ & $34.50$ & $4.33$ $[2.67, 5.89]$ & $3.39$ & $5.51$ \\
PlanRAG & $19.67$ & $19.44$ & $22.11$ & $27.70$ & $29.91$ & $32.25$ & $2.67$ $[1.44, 3.89]$ & $2.65$ & $2.34$ \\ \midrule
\rowgood Four settings & & & & & & & $3.72$ $[2.67, 4.81]$ & & \\
\bottomrule\end{tabular}\end{table}

\subsection{Multi-hop search agents: answer accuracy and lexical memory provenance}
\label{app:multihop}
In a multi-hop search agent, answers to sub-questions reach the final step only
through memory. The agent works in hops. At each hop a planner prompt writes one
sub-question from the main question and the stored records (fresh context),
BM25 over the whole corpus returns the top six cards for it, and the frozen
reader answers. The resulting answer passes through the memory policy, which
permits at most one RepairRead per proposed write. If repair fails, fail-open
stores the original value, whereas ADMIT withholds it from reusable memory
under MFC/OFO. A stored value becomes a
record (sub-question, value). After at most four hops, or when the planner
replies that the records answer the question, the reader synthesizes the final
answer from the records and the top six cards for the main question, and the
answer passes the output check, which is fail-open under both policies. We run
each policy with two supports for that check. The default takes the delivered
main-question cards $B^{\mathrm{text}}$, so an answer composed from records read
at earlier hops usually fails the check and RepairRead extracts a replacement
from cards that do not contain it. The memory-aware check takes
$B^{\mathrm{text}}$ together with the stored values as one serialized string.
The direct-text ADMIT variant checks each stored value against the text of its
own read. The memory-aware variant also permits earlier stored values as
support for intermediate admission (FRAMES diagnostics below); fail-open may
retain values that fail its check. Because stored values are serialized into one support string, a match may cross record boundaries; the memory-aware output check alone does not certify that the complete answer occurs in one original evidence span. For this diagnostic, a stored value has a lexical source trace if it occurs in its own read text or in a single earlier value with such a trace. A final answer overlaps with a stored value lacking this trace if it contains, or is contained in, that value. This string-overlap diagnostic does not establish causal reliance or semantic support of the full answer. A no-memory RAG reference answers from one retrieval for the main question.

The settings are FRAMES~\citep{frames2024} ($824$ questions over the $85{,}419$ text chunks of its
$2{,}500$ Wikipedia articles), 2WikiMultihopQA \citep{ho2020twoWiki} and MuSiQue \citep{trivedi2022musique} ($750$ questions
each, the corpus being all paragraphs of a $1{,}000$-question sample), and
$1{,}062$ further MuSiQue questions over the paragraphs of all $2{,}417$
development questions, searched either in full or with one supporting
article per question removed from every search (as in MuSiQue's unanswerable
contrast questions). The last two use the reader prompt without a refusal
clause (best guess when the context is incomplete). The setup was developed on
FRAMES; for the other four settings the arms and analysis script
were recorded before the run, on questions no earlier run used.

For the pooled intervals, we average the four confirmation settings with equal
weight. We use $4{,}000$ paired question bootstrap resamples (seed $0$), drawing
the complete- and incomplete-corpus MuSiQue conditions jointly by their shared
qid and resampling the two other question sets independently.

With the same check, the ADMIT--fail-open difference ranges from $-0.13$ to $+0.94$ pp across the four confirmation settings, and every interval includes zero. The average difference is $+0.19$ pp ($[-0.44, 0.79]$; Table~\ref{tab:multihop}). These intervals do not establish equivalence. The final-answer overlap diagnostic differs: with the
memory-aware check, $0.13$, $2.67$, $18.36$, and $25.80\%$ of fail-open's final
answers overlap with a stored value lacking a lexical source trace, and none of ADMIT's. The overlap rate is largest when the reader guesses and the corpus lacks a supporting article. Such overlap may be mistaken for evidence-backed answering. In this setting, fail-open's substring EM is low on the $195$ and $274$ questions in the overlap subset (complete and incomplete corpus): $9.74$ and $6.57\%$, versus $38.99$ and $21.83\%$ on the other questions. ADMIT answers the same subset correctly in $20.51$ and $12.04\%$. On the remaining questions ADMIT is $1.27$ and
$1.78$ pp lower, offsetting its gains on the overlap subset. With the strict prompt such
answers are rare ($0.13$ and $2.67\%$) and as accurate as the rest on MuSiQue
($45.00$ versus $46.16\%$, $20$ questions). On FRAMES (development), the $43$ overlap questions go the other way: fail-open scores $44.19\%$ and ADMIT $25.58\%$ ($-18.60$ pp, $[-32.56,-4.65]$).

The memory-aware check itself raises ADMIT's final EM by $2.17$--$7.07$ pp in
the confirmation settings ($+5.25$ pp, $[4.48, 6.07]$, averaged), with the
answered rate unchanged. Under the default check, $25.9$--$50.2\%$ of
synthesized answers fail the check and RepairRead replaces $9.6$--$13.8\%$ of
all final answers; of the replaced answers, $29$--$74$ per setting were correct
before replacement and $4$--$11$ after. Fail-open gains as much from the same
check. The supplementary material includes the $22{,}240$ records with a recomputation
script.

\begin{table}[h]\centering\footnotesize\setlength{\tabcolsep}{1.8pt}
\caption{Multi-hop final substring EM (\%). ADMIT$-$FO contrasts use the memory-aware check (pp, 95\% CI). Overlap: final-answer overlap with a stored value lacking a recursive lexical source trace. FRAMES is developmental.}
\label{tab:multihop}
\begin{tabular}{lrccccccc}\toprule
& & & \multicolumn{2}{c}{Default} & \multicolumn{2}{c}{Memory-aware} & & Overlap \\
\cmidrule(lr){4-5}\cmidrule(lr){6-7}
Setting & $n$ & RAG & FO & ADMIT & FO & ADMIT & ADMIT $-$ FO & FO / ADMIT \\ \midrule
FRAMES & $824$ & $16.38$ & $25.36$ & $24.27$ & $29.61$ & $28.28$ & $-1.33$ $[-2.67, -0.12]$ & $5.22$ / $0$ \\
2WikiMultihopQA & $750$ & $57.07$ & $71.60$ & $71.47$ & $77.07$ & $76.93$ & $-0.13$ $[-0.67, 0.27]$ & $0.13$ / $0$ \\
MuSiQue & $750$ & $26.67$ & $38.93$ & $38.93$ & $46.13$ & $46.00$ & $-0.13$ $[-0.80, 0.40]$ & $2.67$ / $0$ \\
MuSiQue, complete$^{\dagger}$ & $1{,}062$ & $17.61$ & $27.97$ & $28.25$ & $33.62$ & $34.56$ & $0.94$ $[-0.56, 2.45]$ & $18.36$ / $0$ \\
MuSiQue, incomplete$^{\dagger}$ & $1{,}062$ & $12.52$ & $16.20$ & $15.82$ & $17.89$ & $17.98$ & $0.09$ $[-1.22, 1.41]$ & $25.80$ / $0$ \\
\bottomrule\end{tabular}

\smallskip{\footnotesize $^{\dagger}$Reader prompt without a refusal clause.}
\end{table}

\paragraph{FRAMES memory contamination.}
Table~\ref{tab:strict_datasets} uses the default direct-text admission and
output checks for FRAMES. From the recorded support flags, $128$ of $824$
fail-open runs contain a stored value absent from the OCR/text of its own
read ($15.53\%$), compared with $0$ of $824$ ADMIT runs. Their substring EM
scores are $25.36$ and $24.27$, respectively. These counts cover the
intermediate values actually stored; the final output is not appended to
memory in this protocol. They measure memory contamination rather than
final-answer overlap. The memory-aware variant also allows previously
stored values as support for intermediate admission. In that variant, $6$ of
$824$ ADMIT runs ($0.73\%$) store a value absent from the current read's text
but present in earlier admitted values with a lexical source trace; its source-trace and final-overlap
diagnostics remain zero. Table~\ref{tab:strict_datasets} uses the direct-text
variant so that its contamination criterion matches the other rows. The
supplementary script \texttt{recompute\_frames\_contamination.py} reproduces
the counts.

The released full hop traces identify $128$ runs with at least one
\texttt{NO\_COMMIT} ($15.53\%$). Reader cost is reconstructed as $3{,}349$
initial hop and synthesis reads, $265$ intermediate RepairRead calls, and
$274$ final RepairRead calls: $3{,}888$ reader calls in total, or $4.718$ per
question. Planner calls are excluded.

We evaluate hard refusal by matched-output replay of these ADMIT traces.
After an intermediate failed repair, both policies expose no answer value
and add the same sub-question to the unresolved list. The planner and final
reader therefore receive identical admitted values and unresolved questions
at every hop. The replay preserves those inputs and all reader outputs,
but replaces the final answer with the fixed refusal when the final repair
fails. This replaces $178$ final answers, including $63$ substring-correct
answers, leaving $137/824$ correct ($16.63$ EM), with zero contamination and
the same reader cost. This is a controlled replay rather than a separately
generated hard-refusal trajectory. The released
\texttt{frames\_admit\_trace\_20261106.jsonl} and the recomputation script
verify the unchanged memory projection and reproduce the replay result.

\paragraph{An improved agent.} To test whether the small base-agent accuracy differences reflect a weak
agent, we change the agent identically under both policies, with the
memory-aware check. Each stored value that occurs in the text it was read from
keeps that card and a span of $220$ characters on either side, which the
planner sees and the final reader receives with its cards (at most four more);
a repeated sub-question is re-planned once with the titles of the articles
found so far; and a search also returns the best card of up to two corpus
articles whose titles the query names, BM25 filling the remaining slots. The
changes were developed on development questions of FRAMES, 2WikiMultihopQA, and
MuSiQue. The arms and analysis script were then recorded before a
run on $1{,}000$ 2WikiMultihopQA validation questions outside the earlier sample
and $1{,}000$ MuSiQue training questions, none used by an earlier run, each set
searched over the paragraphs of its questions with the strict prompt. Averaged across the two datasets, the improved agent raises final EM by $1.90$ pp under fail-open ($[0.30, 3.50]$) and by $1.55$ pp under ADMIT ($[0.00, 3.20]$; Table~\ref{tab:multihop_improved}). ADMIT is $0.30$ pp below fail-open
($[-0.55, -0.10]$): the two policies have the same EM on every 2WikiMultihopQA
question and differ on six MuSiQue questions, all in fail-open's favor.
Fail-open's final answers overlap with a stored value lacking a lexical source trace in $0.70$ and
$2.20\%$ of the questions, ADMIT's in none. Both policies gain from the improved agent, while ADMIT has a small measured EM cost. Admission also changes which stored values can overlap with final answers. The supplementary material includes the $10{,}000$ records with a
recomputation script. App.~\ref{app:shared_memory} shares the records of this
agent across questions.

\begin{table}[h]\centering\footnotesize\setlength{\tabcolsep}{2.2pt}
\caption{Multi-hop evaluation on previously unused questions with the memory-aware check (substring EM, \%). Contrasts and Overlap refer to the improved agent; definitions follow Table~\ref{tab:multihop}.}
\label{tab:multihop_improved}
\begin{tabular}{lrccccccc}\toprule
& & & \multicolumn{2}{c}{Base} & \multicolumn{2}{c}{Improved} & & Overlap \\
\cmidrule(lr){4-5}\cmidrule(lr){6-7}
Setting & $n$ & RAG & FO & ADMIT & FO & ADMIT & ADMIT $-$ FO & FO / ADMIT \\ \midrule
2WikiMultihopQA & $1{,}000$ & $38.70$ & $67.10$ & $67.20$ & $68.90$ & $68.90$ & $0.00$ $[0.00, 0.00]$ & $0.70$ / $0$ \\
MuSiQue & $1{,}000$ & $22.90$ & $45.20$ & $45.20$ & $47.20$ & $46.60$ & $-0.60$ $[-1.10, -0.20]$ & $2.20$ / $0$ \\ \midrule
Average & & $30.80$ & $56.15$ & $56.20$ & $58.05$ & $57.75$ & $-0.30$ $[-0.55, -0.10]$ & \\
\bottomrule\end{tabular}
\end{table}

\subsection{Memory shared across questions}
\label{app:shared_memory}
In the settings above each question starts with empty memory. When questions
about the same documents arrive in sequence, records stored for one question
can serve later ones, and a wrong record can reach answers it was not read
for. We test whether admission matters more there. A stream is a sequence of
development questions that share facts: on MuSiQue, $200$ streams of $2$ to $6$
questions whose decompositions use the same supporting paragraph with the same
step answer ($1{,}100$ questions); on TAT-QA, the $274$ development documents
with their six questions each ($1{,}644$ questions), with one card per table row
and one per paragraph. The improved agent of App.~\ref{app:multihop} (strict
prompt) answers the questions of a stream in order. After each question, its
stored records (sub-question, value, and support span) are published to the
later questions of the stream, which see them in the planner prompt and as one
card. We score the later questions that need a fact an earlier question of
their stream needed ($900$ on MuSiQue, $800$ on TAT-QA). With sources available, every card
stays searchable; with sources revoked, the cards of those facts are removed
from the later question's searches, as when a document read in an earlier
session can no longer be opened. The arms are no sharing, fail-open and ADMIT
each sharing every stored record, and an oracle that shares only the fail-open
records whose value matches a fact or the answer of their own question. We
report substring EM on MuSiQue and the official TAT-QA EM on later questions,
with $4{,}000$ stream resamples.

Sharing carries much of the accuracy when sources are revoked: with fail-open sharing, later-question EM rises from $11.22$ to $28.67\%$ on MuSiQue and from $7.38$ to $14.62\%$ on TAT-QA (Table~\ref{tab:shared_memory}). The observed ADMIT--fail-open differences are $-0.56$ and $-1.00$ pp on MuSiQue and $0.00$ pp on TAT-QA; all confidence intervals include zero. Between $47.8$ and $52.3\%$
of the shared fail-open records have values matching no reference fact or answer
of their source question. Yet $98.1$--$98.7\%$ of these records have values that
occur in the support span delivered for the write and pass $g_{\mathrm{lex}}$, and ADMIT shares nearly as many records ($2{,}470$
against $2{,}540$ on MuSiQue with sources revoked). On MuSiQue, the reference-based oracle improves later-question EM over fail-open by $5.00$ pp with sources revoked and $7.78$ pp with sources available. With sources revoked, $205$ later fail-open answers repeat a reference-nonmatching value, and $11$ of these answers are correct.
On TAT-QA, the oracle's observed gains are small ($0.12$ and $0.25$ pp), and both confidence intervals include zero. Most such records
are correct table values that their own question did not need, and of the
$159$ later answers that repeat one, $84$ are correct under substring EM.

A relational check does not reach the MuSiQue oracle either. We asked
Qwen3-VL-8B (the reader) and Qwen3-VL-32B whether the card each fail-open
record was read from states that its value answers its sub-question. Among
records whose sub-question matches a decomposition step of their question, the
check separates values that differ from the step answer with AUC $0.70$ and
$0.72$ (8B; sources revoked and available) and $0.69$ and $0.71$ (32B). Among
records that a later answer repeats, it separates those repeated by a wrong
answer with AUC $0.56$ and $0.62$ (8B) and $0.58$ and $0.64$ (32B).
Withholding the records the 32B check rejects ($P(\text{Yes})<0.5$, $37.6\%$ of
all records) would remove $204$ of the $404$ records repeated by a wrong later
answer and $99$ of the $295$ repeated only by correct ones (sources revoked).
The 32B check accepts with $P(\text{Yes})>0.9$ $118$ of the $279$ step-matched
records whose value differs from the step answer. In the cases we inspected, the value
is what the card states for a slightly different sub-question (GDP rather than
GDP per person), a different year of a recurring event, or another valid answer
to an underspecified sub-question. Part of the oracle's gain thus comes from
keeping values that agree with the dataset's reference facts, which no check of
a record against its source can see. With memory shared across questions,
memory carries much of the accuracy, but many records that sharing spreads match no reference fact and still pass the lexical check. These results do not establish an accuracy benefit from lexical admission in the shared-memory setting. The supplementary material includes the $21{,}952$ question records and the
$5{,}262$ relation-check records with a recomputation script.

\begin{table}[h]\centering\footnotesize\setlength{\tabcolsep}{2.2pt}
\caption{Shared-memory results on later development questions (EM, \%). Nonmatch: shared records whose values match no reference fact or answer of their source question. Intervals use stream resampling. Differences use unrounded per-question scores.}
\label{tab:shared_memory}
\begin{tabular}{llrccccccc}\toprule
Dataset & Sources & $n$ & None & FO & ADMIT & Oracle & ADMIT $-$ FO & Oracle $-$ FO & Nonmatch \\ \midrule
MuSiQue & revoked & $900$ & $11.22$ & $28.67$ & $28.11$ & $33.67$ & $-0.56$ $[-2.37, 1.16]$ & $5.00$ $[2.07, 8.19]$ & $51.50$ \\
MuSiQue & available & $900$ & $32.11$ & $38.44$ & $37.44$ & $46.22$ & $-1.00$ $[-3.29, 1.47]$ & $7.78$ $[3.61, 12.25]$ & $47.76$ \\
TAT-QA & revoked & $800$ & $7.38$ & $14.62$ & $14.62$ & $14.75$ & $0.00$ $[-1.01, 0.99]$ & $0.12$ $[-1.24, 1.42]$ & $52.27$ \\
TAT-QA & available & $800$ & $19.00$ & $20.50$ & $20.50$ & $20.75$ & $0.00$ $[-0.93, 0.98]$ & $0.25$ $[-1.10, 1.60]$ & $51.38$ \\
\bottomrule\end{tabular}
\end{table}

\subsection{Refusal-repair extension}
\label{app:refusal_repair}

\paragraph{Where repair helps.} Repairing every query raises static EM to
$43.46$ at $2.000$ calls/q. Almost all of this gain comes from initial refusals,
which ADMIT records without a further call: a RepairRead turns $34$ of the
$271$ initial refusals into admitted correct values, whereas among the $711$
admitted initial answers it corrects $7$ and breaks $5$. A router that scores
candidate values cannot target this gain, because a refusal carries no value.

\paragraph{Repairing initial refusals.} The refusal-repair extension
(Sec.~\ref{sec:commit}) spends one RepairRead on an initial refusal and admits
the repaired value only if it is a non-refusal that passes the same lexical
check. We generate the calibration-partition RepairRead outputs using the same
reader, packet construction, and prompt as in the reporting partition. In the dynamic comparison, we rerun the $335$ ADMIT and
$334$ fail-open query--agent pairs whose trajectory records an initial refusal,
with and without the rule; the other pairs are identical by construction. The
reruns reproduce the released EM and calls on $310/335$ and $312/334$ pairs.
Under ADMIT the rule changes $10$ dynamic outcomes from wrong to correct and
none from correct to wrong; its gain under fail-open is the same in every agent
(Table~\ref{tab:refusal_repair}). The terminal replay repairs the $1{,}766$
initial refusals of the eighteen upstreams on their frozen packets ($49$ wins,
no losses; mean calls/q rise from $1.109$ to $1.436$). In typed PlanRAG transfer, the
official score changes by $+2.21$ ANLS on DUDE ($[0.33, 4.22]$), $+0.05$ F$_1$
on TAT-QA, and $-1.67$ generalized accuracy on MMLongBench-Doc
($[-3.33, 0.00]$). All six MMLongBench-Doc losses are questions whose reference
is \emph{Not answerable}, where the scorer credits the fixed refusal.

\begin{table}[h]\centering\small\setlength{\tabcolsep}{4pt}
\caption{\textbf{Repairing initial refusals.} Substring EM (\%) / reader
calls/q without and with refusal repair (+R). $\Delta$: +R minus base with a 95\%
qid bootstrap CI. Differences use unrounded per-query scores.}
\label{tab:refusal_repair}
\begin{tabular}{@{}llrrr@{}}\toprule
Setting & Policy & Base & +R & $\Delta$ \\ \midrule
Static, calibration & ADMIT & 40.88 / 1.129 & 43.37 / 1.360 & $+2.50$ $[+1.64,+3.44]$ \\
Static, reporting & ADMIT & 40.36 / 1.155 & 43.29 / 1.388 & $+2.93$ $[+1.98,+3.96]$ \\
\addlinespace[3pt]
Dynamic, ReAct & ADMIT & 33.67 / 2.400 & 34.67 / 3.067 & $+1.00$ $[0.00,+2.33]$ \\
 & Fail-open & 33.67 / 2.350 & 34.67 / 3.013 & $+1.00$ $[0.00,+2.33]$ \\
Dynamic, PlanRAG & ADMIT & 32.00 / 3.417 & 33.33 / 4.237 & $+1.33$ $[+0.33,+2.67]$ \\
 & Fail-open & 33.33 / 3.437 & 34.67 / 4.260 & $+1.33$ $[+0.33,+2.67]$ \\
Dynamic, AutoGen & ADMIT & 33.33 / 2.400 & 34.33 / 3.010 & $+1.00$ $[0.00,+2.33]$ \\
 & Fail-open & 34.00 / 2.373 & 35.00 / 2.983 & $+1.00$ $[0.00,+2.33]$ \\
Dynamic, pooled & ADMIT & 33.00 / 2.739 & 34.11 / 3.438 & $+1.11$ $[+0.33,+2.22]$ \\
 & Fail-open & 33.67 / 2.720 & 34.78 / 3.419 & $+1.11$ $[+0.33,+2.22]$ \\
\addlinespace[3pt]
Terminal, 18 upstreams & ADMIT & 36.24 / 1.109 & 37.15 / 1.436 & $+0.91$ $[+0.37,+1.61]$ \\
\bottomrule\end{tabular}\end{table}

\section{Strict-contract portability replay}
\label{app:strict_portability}
We generate new reader outputs under the strict execution contract on fixed evaluation samples to test portability. All generations use
Qwen3-VL-8B-Instruct with greedy decoding and the frozen checkpoint used above.
The terminal protocol uses a text-only reader with $4{,}500$ reader-visible
text tokens, so its withholding rates, like its EM, are not comparable with
the static multimodal control; the dataset
PlanRAG protocol retains its $12{,}000$-token inline packet budget. The lexical
gate and RepairRead see the exact same delivered OCR/text, with packet hashes
and full prompts retained for verification. The final strict override removes
the H1 gate bypass. The legacy runtime FACT tag aliases ADMITTED; downstream
consumption uses only that typed projection.

The eighteen upstreams are frozen retrieval/packing artifacts. PILAR
is a frozen packet artifact; RAPTOR, Late Chunking, LumberChunker, HopRAG, and MoLoRAG are local
reproductions, and ColPali pages are read through their OCR/text. Fixed-length uses windows of $512$ whitespace-delimited words with an overlap of $64$ words. For background on semantic chunking, see \citet{qu2025semantic}. Our Semantic baseline groups adjacent sentences using TF--IDF cosine similarity, with a $512$-word cap. The Meta Chunking row uses a prompted variant that identifies topic-change sentence indices and caps each resulting chunk at $512$ words. The GTE and Qwen3-Embedding rows use gte-Qwen2-7B-instruct and Qwen3-Embedding-0.6B, respectively. The text retrievers rank the same section cards without document routing. Hybrid combines separately min--max-normalized BM25 and Qwen3-Embedding scores by a weighted sum~\citep{bruch2024hybrid}; the page-text row instead ranks whole-page OCR/text with Qwen3-Embedding-0.6B. HopRAG follows the released code's graph construction and \texttt{bfs\_node} traversal with its prompts and Qwen3-8B~\citep{yang2025qwen3}: nodes are the OCR/text chunks, each question's graph covers the documents of its dense (bge-base-en-v1.5~\citep{xiao2023cpack}) top-$10$ entry nodes, as the released per-question graphs cover each question's documents, and traversal runs four hops. MoLoRAG follows the released beam search (beam $3$, four hops, $\alpha=0.4$, threshold $0.3$) with its training-free Qwen2.5-VL-3B~\citep{qwen25vl2025} page judge over ColPali scores and page graphs of the documents of the ColPali top-$20$ pages; its selected pages are read through their OCR/text. All eighteen are serialized identically (top-$10$ units, $4{,}500$-token packet). Table~\ref{tab:strict_upstream} lists every pipeline. No upstream is retrained. Mean terminal-reader cost ranges from $1.080$ to $1.143$ calls per query; the released per-pipeline summaries retain the complete call counts.
The terminal replay uses the first $300$ questions of a fixed seed-42
M$3$DocVQA validation sample shared by the frozen PILAR artifact. It is not
the dynamic sample: $287$ of its questions are candidate-complete and $133$
lie in the static reporting partition. The replayed rule has no fitted
component, so this sample tests only the portability of the fixed rule. Terminal
FO and ADMIT share newly generated candidate/repair outputs and thus answers and calls.

The dataset replay executes the frozen final PlanRAG function. Identical
prompts within a qid are memoized across policies; divergent synthesis
prompts are generated separately. An independent CPU replay from all recorded
prompt/output pairs reproduces every intermediate record, projection-dependent
synthesis prompt, final answer, and call count. Reader/repair calls and the
one planning call are recorded separately from actual unique model invocations.

The samples are fixed sets of $300$ scalar-answer qids per dataset. DUDE
comes from the public train-tagged sample, TAT-QA from dev, and MMLongBench-Doc
from its public release split. We do not claim a previously unused
held-out sample. Official scorer code is pinned by commit and hash. TAT-QA
scale is parsed only from the predicted numeric suffix, never from gold.
MMLongBench maps the fixed refusal to Not answerable and applies the official
scalar typed scorer directly; no GPT-4o extraction is used. In the MMLongBench
sample, $83$ of $300$ references are Not answerable; all eight questions on which
hard refusal outscores ADMIT are among them, and neither of the two questions on
which ADMIT outscores hard refusal is. The paired ADMIT--hard-refusal difference is $-2.00$ pp ($[-4.00,0.00]$); excluding these $83$ questions, the scores
are $17.18$ for ADMIT, $16.72$ for fail-open, and $16.26$ for hard refusal. The appropriate output policy therefore depends on the task, even under a fixed admission rule.

Confidence intervals resample matched qids $10{,}000$ times within each fixed
setting (Tables~\ref{tab:portability_terminal_ci} and~\ref{tab:portability_dataset_ci}).
No pooled significance test is reported. Table~\ref{tab:portability_all_policies} adds substring EM and reader costs to the task scores and memory outcomes in Table~\ref{tab:strict_datasets}.
\begin{table}[h]\centering\small
\caption{Terminal paired contrasts (pp, 95\% CI). ADMIT and fail-open have identical answers and reader-call counts. $^\dagger$: local reproduction. Scores describe the shared $4{,}500$-token protocol, not published benchmark results; differences use unrounded per-query scores.}
\label{tab:portability_terminal_ci}
\begin{tabular}{lrr}\toprule Setting & Contamination vs FO & EM vs hard refusal \\ \midrule
BM25 & $-7.33$ [$ -10.33, -4.33 $] & $+4.67$ [$ +2.33, +7.00 $] \\
GTE & $-8.33$ [$ -11.67, -5.33 $] & $+4.00$ [$ +2.00, +6.33 $] \\
Qwen3-Embedding & $-9.33$ [$ -12.67, -6.33 $] & $+6.00$ [$ +3.33, +9.00 $] \\
Hybrid & $-6.00$ [$ -9.00, -3.33 $] & $+4.00$ [$ +2.00, +6.33 $] \\
\midrule
Page text & $-8.67$ [$ -12.00, -5.67 $] & $+4.00$ [$ +2.00, +6.33 $] \\
Fixed-length & $-6.00$ [$ -9.00, -3.33 $] & $+3.67$ [$ +1.67, +6.00 $] \\
Semantic & $-4.67$ [$ -7.33, -2.33 $] & $+3.33$ [$ +1.33, +5.33 $] \\
LumberChunker$^\dagger$ & $-5.33$ [$ -8.00, -3.00 $] & $+4.00$ [$ +2.00, +6.33 $] \\
Meta Chunking & $-6.67$ [$ -9.67, -4.00 $] & $+3.67$ [$ +1.67, +6.00 $] \\
Late Chunking$^\dagger$ & $-7.33$ [$ -10.33, -4.33 $] & $+5.00$ [$ +2.67, +7.67 $] \\
\midrule
ColPali & $-3.33$ [$ -5.33, -1.33 $] & $+1.67$ [$ +0.33, +3.33 $] \\
MoLoRAG$^\dagger$ & $-4.67$ [$ -7.33, -2.33 $] & $+2.67$ [$ +1.00, +4.67 $] \\
\midrule
RAPTOR$^\dagger$ & $-4.67$ [$ -7.33, -2.33 $] & $+3.00$ [$ +1.33, +5.00 $] \\
HopRAG$^\dagger$ & $-6.33$ [$ -9.33, -3.67 $] & $+3.33$ [$ +1.33, +5.67 $] \\
MultiDocFusion & $-8.67$ [$ -12.00, -5.67 $] & $+5.00$ [$ +2.67, +7.67 $] \\
M3DocDep & $-6.00$ [$ -8.67, -3.33 $] & $+3.33$ [$ +1.33, +5.33 $] \\
HiKEY & $-5.33$ [$ -8.00, -3.00 $] & $+3.33$ [$ +1.33, +5.33 $] \\
PILAR & $-7.00$ [$ -10.00, -4.33 $] & $+4.33$ [$ +2.00, +6.67 $] \\
\bottomrule\end{tabular}
\end{table}
\begin{table}[h]\centering\small
\caption{Dataset contrasts: ADMIT minus fail-open (95\% CI), computed from unrounded per-query scores. Score and contamination differences are pp; call differences are reader calls/q. Protocol and benchmark-comparability notes follow Table~\ref{tab:strict_datasets}.}
\label{tab:portability_dataset_ci}
\begin{tabular}{lrrr}\toprule Dataset & Task score & Contamination & Calls/q \\ \midrule
DUDE & $-0.06$ [$ -1.00, +0.81 $] & $-15.67$ [$ -19.67, -11.67 $] & $-0.03$ [$ -0.05, -0.01 $] \\
TAT-QA & $-0.02$ [$ -1.01, +0.97 $] & $-28.67$ [$ -34.00, -23.67 $] & $+0.00$ [$ -0.01, +0.01 $] \\
MMLongBench-Doc & $+1.00$ [$ +0.00, +2.33 $] & $-16.67$ [$ -21.00, -12.67 $] & $-0.01$ [$ -0.02, +0.00 $] \\
\bottomrule\end{tabular}\end{table}

\begin{table}[h]\centering\small\setlength{\tabcolsep}{5pt}
\caption{Additional dataset-transfer metrics. EM: substring EM (\%); Calls/q: reader calls. Protocol and benchmark-comparability notes follow Table~\ref{tab:strict_datasets}.}
\label{tab:portability_all_policies}
\begin{tabular}{lrrrrrr}\toprule
 & \multicolumn{2}{c}{Fail-open} & \multicolumn{2}{c}{Hard refusal} & \multicolumn{2}{c}{ADMIT} \\
\cmidrule(lr){2-3}\cmidrule(lr){4-5}\cmidrule(lr){6-7}
Dataset & EM & Calls/q & EM & Calls/q & EM & Calls/q \\
\midrule
DUDE & 23.00 & 3.467 & 22.00 & 3.440 & 23.00 & 3.440 \\
TAT-QA & 38.67 & 3.893 & 34.33 & 3.893 & 38.33 & 3.893 \\
MMLongBench-Doc & 13.33 & 3.360 & 12.67 & 3.353 & 13.67 & 3.353 \\
\bottomrule\end{tabular}
\end{table}

\FloatBarrier
\section{Transcript reuse, answer metrics, and human audits}

\subsection{Transcript reuse and interface validation}
\label{app:interface_audits}

\paragraph{Historical transcript reuse.}
MFC/OFO keeps the tentative value in the conversation transcript, so a module
that rereads the transcript can still reuse it. A separate replay reruns
all $183$ \texttt{NO\_COMMIT} writes of a historical dynamic agent run ($112$ intermediate and $71$ terminal writes in $101$ trajectories) with the same reader and packet under three
prompt designs (Table~\ref{tab:transcript_reuse}); the prior candidate never
counts as evidence. With the question alone, the reader regenerates the withheld
candidate in $69.40\%$ of cases. Prepending the prior answer raises qid-averaged repetition
by $15.75$ pp (qid-cluster CI $[6.20,25.82]$). Tagging it as unverified and not
evidence lowers qid-averaged repetition by $20.66$ pp relative to plain reuse
($[-31.16,-10.93]$) but does not remove it. A module that treats the
transcript as evidence therefore needs the same admission check; a visible tag
alone is insufficient. MFC/OFO continuity also assumes a retained transcript.
Systems that truncate or reuse it must gate that channel, and deployments that
must verify every shown answer can refuse after failed repair (hard refusal).

\begin{table}[h]\centering\small\setlength{\tabcolsep}{6pt}
\caption{Historical transcript reuse. Repetition and support rates use the $183$ \texttt{NO\_COMMIT} writes; substring EM uses the $71$ terminal-write cases with valid reference answers. Arm rates weight events; contrasts weight qids equally. Supported: non-refusal substring of delivered text.}
\label{tab:transcript_reuse}
\begin{tabular}{l c c c}
\toprule
Prompt design & Repeats withheld candidate & Supported output & Substr.\ EM \\
\midrule
Question only & $69.40\%$ & $3.28\%$ & $45.07\%$ \\
Prior answer prepended & $75.96\%$ & $4.92\%$ & $46.48\%$ \\
Prior answer tagged \texttt{UNVERIFIED} & $60.66\%$ & $4.37\%$ & $43.66\%$ \\
\bottomrule
\end{tabular}
\end{table}

\paragraph{Formative human protocol.}
The same three external annotators used elsewhere in the paper completed one
independent rating pass each; they volunteered without
compensation. Each form contained $37$ cells ($111/111$ unique source task
cells overall), opaque item identifiers, and no condition or scoring-key
metadata. The absolute block compared labeled MFC/OFO, unlabeled MFC/OFO, and
hard refusal; the comparative block counterbalanced their A/B/C order across
annotators. The protocol included the Fact-A scenario, in which a tentative value (Fact A) fails the lexical check and is shown as \texttt{UNVERIFIED},
$18$ real-case ratings per condition, and $18$ evidence-supported controls.
All required responses were present and all visible-stimulus hashes matched the
frozen forms (Table~\ref{tab:interface_validation}).

\begin{table}[h]\centering\small\setlength{\tabcolsep}{5pt}
\caption{Formative interface validation: repeated ratings from three annotators.}
\label{tab:interface_validation}
\begin{tabular}{l c c c}
\toprule
Measure & Labeled MFC/OFO & Unlabeled MFC/OFO & Hard refusal \\
\midrule
Real-case consistency & $18/18$ & $16/18$ & $18/18$ \\
Material contradiction & $0/18$ & $0/18$ & $0/18$ \\
Material confusion & $0/18$ & $2/18$ & $0/18$ \\
Median clarity (1--7) & $7.0$ & $5.0$ & $6.5$ \\
Clearest contract & $36/36$ & $0/36$ & $0/36$ \\
Most useful / overall preferred & $36/36$ & $0/36$ & $0/36$ \\
\bottomrule
\end{tabular}
\end{table}

All three annotators correctly interpreted Fact-A's tentative status, denied
automatic reuse, and required additional evidence ($3/3$ for each),
with material contradiction/confusion $0/3$. For the evidence-supported controls, all $18$ ratings endorsed automatic reuse and admission. These results characterize status interpretation in the evaluated
analyst-facing workflow. Population-level comprehension, trust, and reliance
remain open questions.

\subsection{Complementary M$3$DocVQA metrics}
\label{app:m3_complementary_metrics}

\paragraph{Metric definitions and artifact fields.}
Substring EM retains the legacy artifact name \texttt{raw\_em}. Short-answer
extraction and punctuation/article removal apply only to complementary static
F$_1$ and ANLS. Static value-supported EM multiplies EM by the answer's normalized
substring-support indicator; unsupNR-strict marks non-refusal answers without
that support. Both are averaged over all queries, not only non-refusals. Complementary F$_1$ is SQuAD-style token F$_1$~\citep{rajpurkar2016squad}; ANLS is full-string normalized Levenshtein similarity with threshold $0.5$~\citep{biten2019scene}.

Table~\ref{tab:m3_comparator} uses substring EM as the
primary answer metric. We recompute F$_1$ and ANLS from their final-contract
per-query outputs on the same M$3$DocVQA partition below.

\input{tables/m3_complementary_metrics_final_contract_table}

%% ==========================================================================
\FloatBarrier
\subsection{Human relation-support audit}
\label{app:audit_strat}

\begin{table}[h]
\centering
\caption{Human relation-support labels for sampled commit decisions (\%; $n=300$ per stratum).}
\label{tab:commit_audit}
\small
\setlength{\tabcolsep}{4pt}
\begin{tabular}{lrrrr}
\toprule
Stratum & Relation-supported & Value-present-only & Unsupported & Ambiguous \\
\midrule
Accepted initial & $86.0\%$ & $9.0\%$ & $3.0\%$ & $2.0\%$ \\
Rejected initial & $18.0\%$ & $14.0\%$ & $62.0\%$ & $6.0\%$ \\
Accepted repair & $81.0\%$ & $12.0\%$ & $5.0\%$ & $2.0\%$ \\
\bottomrule
\end{tabular}
\end{table}

Three external annotators independently labeled $900$ commit decisions from an
earlier run and their delivered evidence packs using four classes:
relation-supported, value-present-only, unsupported, and ambiguous.
We report majority-vote labels (Fleiss' $\kappa{=}0.60$). ``Relation-supported'' requires the delivered evidence to
support the answer value under the question's relation, not merely to contain
the value string. Table~\ref{tab:commit_audit} gives the rates.
The audit uses fixed strata of $300$ decisions per decision type, with
$50/200/50$ from VisDoMSlide~\citep{visdom2025}/M$3$DocVQA/FRAMES in each stratum.
The rates describe these sampled strata.

\section{Verifier costs and lexical sensitivity}
\label{app:verifier_diagnostics}

\subsection{Model-based verifiers at the admission boundary}
\label{app:semantic_baselines}
Alternative model-based evidence contracts can be used at the same memory-write
boundary, with corresponding compute and memory-availability costs. This diagnostic predates the final typed-memory replay; its
lexical reference is local to this table, not the definitive ADMIT arm in
Table~\ref{tab:dynamic_summary}.
All three verifiers use the same $300$ qids, agent prompts, RepairRead rule, and
memory format; only the evidence contract changes. The relation arm retains a
substring floor and adds NLI screening over localized OCR/text segments that
contain the candidate value. The citation-bound semantic text arm removes that
floor and requires the verifier to cite a localized segment and judge it to
support the proposed entity--relation--value--qualifier tuple (Table~\ref{tab:semantic_baselines}).

\begin{table}[h!]\centering\small\setlength{\tabcolsep}{4pt}
\caption{Text-verifier comparison. NC: runs with any \texttt{NO\_COMMIT} (\%). Calls include reading, repair, and verification.}
\label{tab:semantic_baselines}
\rowcolors{2}{tablerow}{white}
\begin{tabular}{l l c c c}
\toprule
Agent & Verifier & Substr. EM & NC & Model invocations/q \\
\midrule
ReAct
 & $g_{\mathrm{lex}}$ & $34.67$ & $8.67$ & $3.03$ \\
 & $g_{\mathrm{rel}}$ & $34.33$ & $38.67$ & $7.53$ \\
 & $g_{\mathrm{sem}}$ & $34.33$ & $62.67$ & $9.01$ \\
\midrule
PlanRAG
 & $g_{\mathrm{lex}}$ & $31.67$ & $16.67$ & $3.34$ \\
 & $g_{\mathrm{rel}}$ & $30.00$ & $59.67$ & $6.91$ \\
 & $g_{\mathrm{sem}}$ & $27.33$ & $70.33$ & $7.34$ \\
\midrule
AutoGen
 & $g_{\mathrm{lex}}$ & $34.67$ & $8.33$ & $2.70$ \\
 & $g_{\mathrm{rel}}$ & $34.67$ & $36.33$ & $5.94$ \\
 & $g_{\mathrm{sem}}$ & $35.00$ & $59.33$ & $6.58$ \\
\bottomrule
\end{tabular}
\end{table}

The alternative contracts are operationally compatible with ADMIT, but use
more compute and reject more writes. Relative to $g_{\mathrm{lex}}$, the relation verifier adds
$3.24$--$4.50$ model invocations/q and raises \texttt{NO\_COMMIT} by $28$--$43$ percentage
points; the citation-bound semantic text verifier adds $3.88$--$5.98$ model invocations/q and
raises \texttt{NO\_COMMIT} by $51$--$54$ points.

The semantic text arm admits $38$ lexical nonmatches under its citation
contract. We do not count these cases as correct recoveries. The relation gate and its output diagnostic also
share a checkpoint and observable, so output-level comparisons between them are
policy-proxy results, not independent semantic validation.

These results support a configurable admission boundary. The substring
verifier is the inexpensive default. Deployments can select a model-based
relation or citation-bound contract when the additional cost is justified.
Call counts aggregate heterogeneous invocations: reader, RepairRead, and the
model-based verifier are each counted once per invocation. These are not
FLOP- or wall-clock-normalized costs.

\subsection{OCR and derived-value sensitivity}
\label{app:lexical_sensitivity}

\paragraph{OCR perturbation audit.}
We perturb the exact packets of $150$ lexically supported terminal ADMIT
answers ($50$ per agent) and rerun the reader. Inserting one space inside the
answer span reduces the proportion of lexically supported outputs from $92.00\%$ to $82.67\%$
($-10.00$ pp with each qid weighted equally, $[-17.78,-3.33]$); one OCR-style character
confusion inside the span lowers it to $83.33\%$, and $0.5\%$ alphanumeric
noise across the packet to $89.33\%$. Substring EM changes by at most
$0.67$ pp from the clean $50.00\%$. OCR errors inside the answer span thus
cause rejections without changing answer accuracy.

\paragraph{Derived-value audit.}
The lexical gate cannot admit a value computed from the evidence unless the
result appears verbatim. Among $145$ TAT-QA arithmetic questions in the typed
PlanRAG transfer run, an arithmetic-only replay of the official derivations
reproduces all $145$ official answers, and $117$ packets contain every source
operand but not the answer string. In $12$ of these, ADMIT withholds a terminal
answer that exactly matches the official value; all $12$ packets contain the
table rows and column headers that the derivation uses. Such values need a
typed checker rather than substring support.

%% ==========================================================================

\FloatBarrier
\clearpage
\section*{NeurIPS Paper Checklist}

\begin{enumerate}

\item {\bf Claims}
    \item[] Question: Do the main claims made in the abstract and introduction accurately reflect the paper's contributions and scope?
    \item[] Answer: \answerYes{} % Replace by \answerYes{}, \answerNo{}, or \answerNA{}.
    \item[] Justification: The abstract and introduction frame ADMIT as a bounded-call public memory-write admission policy with separate output and memory actions. On the static candidate-complete reporting partition, ADMIT and final-support retry return identical answers ($40.36$ substring EM) at identical cost ($1.155$ calls/q) but differ in memory admission. The final typed dynamic comparison reports ADMIT minus matched fail-open as $-0.67$ pp substring EM (CI $[-1.33,-0.11]$) and $-13.67$ pp contamination. ADMIT's substring EM is $5.56$ pp higher than that of hard refusal; in a source-blocked replay, its final answers do not overlap with injected values that differ from the main-question reference (fail-open: up to $43.40\%$ of selected cases). With sources blocked, ADMIT raises final EM on selected injection cases by $1.97$--$4.76$ pp over fail-open and $3.17$--$3.54$ pp over matched random withholding. Multi-hop final-answer overlap with a stored value lacking a recursive lexical source trace is zero under ADMIT (fail-open: up to $25.80\%$ on incomplete-corpus MuSiQue without a refusal clause). The extensions are evaluated separately and their gains hold under either memory policy: matched support spans exceed prefix-window controls by $3.72$ pp in EM within ADMIT and also raise EM under fail-open, and refusal repair adds $1.11$ pp under both ADMIT and fail-open at about $0.70$ additional reader calls/q (Sec.~\ref{sec:extensions}; Apps.~\ref{app:injected_replay}--\ref{app:multihop}, \ref{app:refusal_repair}). The lexical guarantee applies only to structured writes checked against the exact post-truncation OCR/text component.
    \item[] Guidelines:
    \begin{itemize}
        \item The answer \answerNA{} means that the abstract and introduction do not include the claims made in the paper.
        \item The abstract and/or introduction should clearly state the claims made, including the contributions made in the paper and important assumptions and limitations. A \answerNo{} or \answerNA{} answer to this question will not be perceived well by the reviewers. 
        \item The claims made should match theoretical and experimental results, and reflect how much the results can be expected to generalize to other settings. 
        \item It is fine to include aspirational goals as motivation as long as it is clear that these goals are not attained by the paper. 
    \end{itemize}

\item {\bf Limitations}
    \item[] Question: Does the paper discuss the limitations of the work performed by the authors?
    \item[] Answer: \answerYes{} % Replace by \answerYes{}, \answerNo{}, or \answerNA{}.
    \item[] Justification: Section~\ref{sec:discuss} states that lexical admission can accept unsupported relations and reject supported answers; that image-only evidence, paraphrases, derived values, and short or Yes/No values matched inside unrelated words require other checks; that multi-claim writes require decomposition; and that source trust, planted text-supported misinformation, conflicts, and changes over time require separate policies. It also states that downstream accuracy gains from withholding writes are unestablished outside the injection settings. Section~\ref{sec:strict_portability} shows that the value of output retention depends on the task, Section~\ref{sec:extensions} that refusal repair can lower the official score on MMLongBench-Doc, and Appendix~\ref{app:corrections} that the dynamic questions were reused during development. Section~\ref{sec:commit} limits the guarantee to lexical presence in structured OCR/text writes. The execution corrections and the separation of earlier protocols from final-policy results are documented in Appendix~\ref{app:corrections}. The formative interface study uses three external annotators and is not presented as population-level trust or reliance evidence.
    \item[] Guidelines:
    \begin{itemize}
        \item The answer \answerNA{} means that the paper has no limitation while the answer \answerNo{} means that the paper has limitations, but those are not discussed in the paper. 
        \item The authors are encouraged to create a separate ``Limitations'' section in their paper.
        \item The paper should point out any strong assumptions and how robust the results are to violations of these assumptions (e.g., independence assumptions, noiseless settings, model well-specification, asymptotic approximations only holding locally). The authors should reflect on how these assumptions might be violated in practice and what the implications would be.
        \item The authors should reflect on the scope of the claims made, e.g., if the approach was only tested on a few datasets or with a few runs. In general, empirical results often depend on implicit assumptions, which should be articulated.
        \item The authors should reflect on the factors that influence the performance of the approach. For example, a facial recognition algorithm may perform poorly when image resolution is low or images are taken in low lighting. Or a speech-to-text system might not be used reliably to provide closed captions for online lectures because it fails to handle technical jargon.
        \item The authors should discuss the computational efficiency of the proposed algorithms and how they scale with dataset size.
        \item If applicable, the authors should discuss possible limitations of their approach to address problems of privacy and fairness.
        \item While the authors might fear that complete honesty about limitations might be used by reviewers as grounds for rejection, a worse outcome might be that reviewers discover limitations that aren't acknowledged in the paper. The authors should use their best judgment and recognize that individual actions in favor of transparency play an important role in developing norms that preserve the integrity of the community. Reviewers will be specifically instructed to not penalize honesty concerning limitations.
    \end{itemize}

\item {\bf Theory assumptions and proofs}
    \item[] Question: For each theoretical result, does the paper provide the full set of assumptions and a complete (and correct) proof?
    \item[] Answer: \answerYes{} % Replace by \answerYes{}, \answerNo{}, or \answerNA{}.
    \item[] Justification: Section~\ref{sec:commit} states the structured-write, exact-packet, no-bypass, typed ADMITTED/STATUS consumer contract, and $g_v=g_{\mathrm{lex}}$ assumptions and gives the direct constructive argument that the procedure in Table~\ref{tab:replan} (Appendix~\ref{app:admission_procedure}) implies $C(\tau)=0$ under the lexical verifier. The guarantee is explicitly lexical rather than semantic and does not transfer unchanged to a verifier with a different acceptance contract.
    \item[] Guidelines:
    \begin{itemize}
        \item The answer \answerNA{} means that the paper does not include theoretical results. 
        \item All the theorems, formulas, and proofs in the paper should be numbered and cross-referenced.
        \item All assumptions should be clearly stated or referenced in the statement of any theorems.
        \item The proofs can either appear in the main paper or the supplemental material, but if they appear in the supplemental material, the authors are encouraged to provide a short proof sketch to provide intuition. 
        \item Inversely, any informal proof provided in the core of the paper should be complemented by formal proofs provided in appendix or supplemental material.
        \item Theorems and Lemmas that the proof relies upon should be properly referenced. 
    \end{itemize}

    \item {\bf Experimental result reproducibility}
    \item[] Question: Does the paper fully disclose all the information needed to reproduce the main experimental results of the paper to the extent that it affects the main claims and/or conclusions of the paper (regardless of whether the code and data are provided or not)?
    \item[] Answer: \answerYes{} % Replace by \answerYes{}, \answerNo{}, or \answerNA{}.
    \item[] Justification: Sections~\ref{sec:setting} and~\ref{sec:commit} define the memory interface, lexical verifier, and admission procedure; Appendix~\ref{app:admission_procedure} gives the complete procedure. Section~\ref{sec:setup} and Appendix~\ref{app:corrections} specify the data and execution contracts: the $2{,}324$ candidate-complete M$3$DocVQA validation qids split into disjoint $1{,}162$-qid calibration and reporting partitions, the $300$-qid dynamic sample run with ReAct, PlanRAG, and AutoGen, the Qwen3-VL-8B-Instruct reader settings, and the exact reader-visible OCR/text checked by the gate. Appendix~\ref{app:strict_portability} specifies the eighteen frozen upstream artifacts and the $300$-question DUDE, TAT-QA, and MMLongBench-Doc samples with their scorers. The supplementary archive (indexed by its \texttt{README.md}) and the public release at \url{https://github.com/ShinJM-maker/ADMIT} contain the strict admission module, agent harness and runners, prompts, execution contract, public aggregate registry, compact per-qid metric outputs, and recomputation scripts.
    \item[] Guidelines:
    \begin{itemize}
        \item The answer \answerNA{} means that the paper does not include experiments.
        \item If the paper includes experiments, a \answerNo{} answer to this question will not be perceived well by the reviewers: Making the paper reproducible is important, regardless of whether the code and data are provided or not.
        \item If the contribution is a dataset and\slash or model, the authors should describe the steps taken to make their results reproducible or verifiable. 
        \item Depending on the contribution, reproducibility can be accomplished in various ways. For example, if the contribution is a novel architecture, describing the architecture fully might suffice, or if the contribution is a specific model and empirical evaluation, it may be necessary to either make it possible for others to replicate the model with the same dataset, or provide access to the model. In general. releasing code and data is often one good way to accomplish this, but reproducibility can also be provided via detailed instructions for how to replicate the results, access to a hosted model (e.g., in the case of a large language model), releasing of a model checkpoint, or other means that are appropriate to the research performed.
        \item While NeurIPS does not require releasing code, the conference does require all submissions to provide some reasonable avenue for reproducibility, which may depend on the nature of the contribution. For example
        \begin{enumerate}
            \item If the contribution is primarily a new algorithm, the paper should make it clear how to reproduce that algorithm.
            \item If the contribution is primarily a new model architecture, the paper should describe the architecture clearly and fully.
            \item If the contribution is a new model (e.g., a large language model), then there should either be a way to access this model for reproducing the results or a way to reproduce the model (e.g., with an open-source dataset or instructions for how to construct the dataset).
            \item We recognize that reproducibility may be tricky in some cases, in which case authors are welcome to describe the particular way they provide for reproducibility. In the case of closed-source models, it may be that access to the model is limited in some way (e.g., to registered users), but it should be possible for other researchers to have some path to reproducing or verifying the results.
        \end{enumerate}
    \end{itemize}

\item {\bf Open access to data and code}
    \item[] Question: Does the paper provide open access to the data and code, with sufficient instructions to faithfully reproduce the main experimental results, as described in supplemental material?
    \item[] Answer: \answerYes{} % Replace by \answerYes{}, \answerNo{}, or \answerNA{}.
    \item[] Justification: The public release at \url{https://github.com/ShinJM-maker/ADMIT} includes the admission module, the agent harness with every compared policy, the static, dynamic, and portability runners with launch scripts, exact prompt templates and hashes, execution settings, compact per-question records, and scripts that recompute the reported aggregates. The datasets and reader weights are available from their original releases; the OCR/text evidence derived from them is not redistributed.
    \item[] Guidelines:
    \begin{itemize}
        \item The answer \answerNA{} means that paper does not include experiments requiring code.
        \item Please see the NeurIPS code and data submission guidelines (\url{https://neurips.cc/public/guides/CodeSubmissionPolicy}) for more details.
        \item While we encourage the release of code and data, we understand that this might not be possible, so \answerNo{} is an acceptable answer. Papers cannot be rejected simply for not including code, unless this is central to the contribution (e.g., for a new open-source benchmark).
        \item The instructions should contain the exact command and environment needed to run to reproduce the results. See the NeurIPS code and data submission guidelines (\url{https://neurips.cc/public/guides/CodeSubmissionPolicy}) for more details.
        \item The authors should provide instructions on data access and preparation, including how to access the raw data, preprocessed data, intermediate data, and generated data, etc.
        \item The authors should provide scripts to reproduce all experimental results for the new proposed method and baselines. If only a subset of experiments are reproducible, they should state which ones are omitted from the script and why.
        \item At submission time, to preserve anonymity, the authors should release anonymized versions (if applicable).
        \item Providing as much information as possible in supplemental material (appended to the paper) is recommended, but including URLs to data and code is permitted.
    \end{itemize}

\item {\bf Experimental setting/details}
    \item[] Question: Does the paper specify all the training and test details (e.g., data splits, hyperparameters, how they were chosen, type of optimizer) necessary to understand the results?
    \item[] Answer: \answerYes{} % Replace by \answerYes{}, \answerNo{}, or \answerNA{}.
    \item[] Justification: Reader hyperparameters, prompt variants, OCR/text budget, verifier scope, the disjoint reporting partition, and the paired-bootstrap protocol are specified in Section~\ref{sec:setup} and Appendix~\ref{app:corrections}; the candidate interface is in Appendix~\ref{app:engine}. The final static and dynamic policies are deterministic.
    \item[] Guidelines:
    \begin{itemize}
        \item The answer \answerNA{} means that the paper does not include experiments.
        \item The experimental setting should be presented in the core of the paper to a level of detail that is necessary to appreciate the results and make sense of them.
        \item The full details can be provided either with the code, in appendix, or as supplemental material.
    \end{itemize}

\item {\bf Experiment statistical significance}
    \item[] Question: Does the paper report error bars suitably and correctly defined or other appropriate information about the statistical significance of the experiments?
    \item[] Answer: \answerYes{} % Replace by \answerYes{}, \answerNo{}, or \answerNA{}.
    \item[] Justification: Paired-by-query bootstrap CIs are reported for the static answer--cost comparisons and qid-cluster bootstrap CIs ($10{,}000$ draws) for the final dynamic policy contrasts. For ADMIT minus matched fail-open, the substring-EM CI is $[-1.33,-0.11]$ and therefore excludes zero; the paper reports this as a small measured answer cost. Lexical zero follows constructively from the admission rule. The controlled distractor audit reports Wilson 95\% intervals (Appendix~\ref{app:distractor_audit}).
    \item[] Guidelines:
    \begin{itemize}
        \item The answer \answerNA{} means that the paper does not include experiments.
        \item The authors should answer \answerYes{} if the results are accompanied by error bars, confidence intervals, or statistical significance tests, at least for the experiments that support the main claims of the paper.
        \item The factors of variability that the error bars are capturing should be clearly stated (for example, train/test split, initialization, random drawing of some parameter, or overall run with given experimental conditions).
        \item The method for calculating the error bars should be explained (closed form formula, call to a library function, bootstrap, etc.)
        \item The assumptions made should be given (e.g., Normally distributed errors).
        \item It should be clear whether the error bar is the standard deviation or the standard error of the mean.
        \item It is OK to report 1-sigma error bars, but one should state it. The authors should preferably report a 2-sigma error bar than state that they have a 96\% CI, if the hypothesis of Normality of errors is not verified.
        \item For asymmetric distributions, the authors should be careful not to show in tables or figures symmetric error bars that would yield results that are out of range (e.g., negative error rates).
        \item If error bars are reported in tables or plots, the authors should explain in the text how they were calculated and reference the corresponding figures or tables in the text.
    \end{itemize}

\item {\bf Experiments compute resources}
    \item[] Question: For each experiment, does the paper provide sufficient information on the computer resources (type of compute workers, memory, time of execution) needed to reproduce the experiments?
    \item[] Answer: \answerYes{} % Replace by \answerYes{}, \answerNo{}, or \answerNA{}.
    \item[] Justification: In static evaluation, ADMIT adds at most one frozen-reader call per qid beyond the baseline read; total reader cost is at most two calls/q ($1.155$ observed). In dynamic evaluation, this limit applies per proposed write, and the paper reports initial, synthesis, and repair reader calls/q, excluding planning and reasoning. The portability replay separately records planning calls; verifier diagnostics report their added model invocations. Experiments ran on a single $8$-GPU server (RTX A$6000$). The final typed dynamic rerun ($3{,}041$ newly generated trajectories) used about $4.7$ GPU-hours on two GPUs; the eight-upstream terminal replay and dataset portability replay took about $16$ and $57$ minutes of wall-clock time on two GPUs, respectively. Across all eighteen upstreams, the terminal-reader summaries record $5{,}989$ reader generations ($2{,}657$ original, $2{,}670$ additional, and $662$ graph-upstream generations); shared-output policy replay does not triple this count. This count excludes upstream retrieval/graph construction and its model calls.
    \item[] Guidelines:
    \begin{itemize}
        \item The answer \answerNA{} means that the paper does not include experiments.
        \item The paper should indicate the type of compute workers CPU or GPU, internal cluster, or cloud provider, including relevant memory and storage.
        \item The paper should provide the amount of compute required for each of the individual experimental runs as well as estimate the total compute. 
        \item The paper should disclose whether the full research project required more compute than the experiments reported in the paper (e.g., preliminary or failed experiments that didn't make it into the paper). 
    \end{itemize}
    
\item {\bf Code of ethics}
    \item[] Question: Does the research conducted in the paper conform, in every respect, with the NeurIPS Code of Ethics \url{https://neurips.cc/public/EthicsGuidelines}?
    \item[] Answer: \answerNo{} % Replace by \answerYes{}, \answerNo{}, or \answerNA{}.
    \item[] Justification: The external annotators participated voluntarily and received no compensation. We therefore do not claim full compliance with the compensation provision of the NeurIPS Code of Ethics.
    \item[] Guidelines:
    \begin{itemize}
        \item The answer \answerNA{} means that the authors have not reviewed the NeurIPS Code of Ethics.
        \item If the authors answer \answerNo, they should explain the special circumstances that require a deviation from the Code of Ethics.
        \item The authors should make sure to preserve anonymity (e.g., if there is a special consideration due to laws or regulations in their jurisdiction).
    \end{itemize}

\item {\bf Broader impacts}
    \item[] Question: Does the paper discuss both potential positive societal impacts and negative societal impacts of the work performed?
    \item[] Answer: \answerYes{} % Replace by \answerYes{}, \answerNo{}, or \answerNA{}.
    \item[] Justification: Section~\ref{sec:discuss} discusses unsupported relations, supported answers
withheld from memory, source trust, and conflicts. Sections~\ref{sec:setting}
and~\ref{sec:commit} specify packet-linked audit records and controlled
consumer access. The audits do not eliminate residual risk. Potential negative impacts include over-trust in answers shown as UNVERIFIED, under-use of correct answers that fail the lexical check (Appendix~\ref{app:withheld_accuracy} reports that withheld M$3$DocVQA answers are not detectably less accurate), and misreading the runtime FACT tag as a correctness judgment (Appendix~\ref{app:agent_loops} states that it is not).
    \item[] Guidelines:
    \begin{itemize}
        \item The answer \answerNA{} means that there is no societal impact of the work performed.
        \item If the authors answer \answerNA{} or \answerNo, they should explain why their work has no societal impact or why the paper does not address societal impact.
        \item Examples of negative societal impacts include potential malicious or unintended uses (e.g., disinformation, generating fake profiles, surveillance), fairness considerations (e.g., deployment of technologies that could make decisions that unfairly impact specific groups), privacy considerations, and security considerations.
        \item The conference expects that many papers will be foundational research and not tied to particular applications, let alone deployments. However, if there is a direct path to any negative applications, the authors should point it out. For example, it is legitimate to point out that an improvement in the quality of generative models could be used to generate Deepfakes for disinformation. On the other hand, it is not needed to point out that a generic algorithm for optimizing neural networks could enable people to train models that generate Deepfakes faster.
        \item The authors should consider possible harms that could arise when the technology is being used as intended and functioning correctly, harms that could arise when the technology is being used as intended but gives incorrect results, and harms following from (intentional or unintentional) misuse of the technology.
        \item If there are negative societal impacts, the authors could also discuss possible mitigation strategies (e.g., gated release of models, providing defenses in addition to attacks, mechanisms for monitoring misuse, mechanisms to monitor how a system learns from feedback over time, improving the efficiency and accessibility of ML).
    \end{itemize}
    
\item {\bf Safeguards}
    \item[] Question: Does the paper describe safeguards that have been put in place for responsible release of data or models that have a high risk for misuse (e.g., pre-trained language models, image generators, or scraped datasets)?
    \item[] Answer: \answerNA{} % Replace by \answerYes{}, \answerNo{}, or \answerNA{}.
    \item[] Justification: The paper releases no model or dataset with a high risk for misuse. The release contains no new generative model or model weights. The supplementary material and the public release include the admission module, agent harness and runners, prompts, execution contract, aggregate registry, and compact per-question records under a permissive license.
    \item[] Guidelines:
    \begin{itemize}
        \item The answer \answerNA{} means that the paper poses no such risks.
        \item Released models that have a high risk for misuse or dual-use should be released with necessary safeguards to allow for controlled use of the model, for example by requiring that users adhere to usage guidelines or restrictions to access the model or implementing safety filters. 
        \item Datasets that have been scraped from the Internet could pose safety risks. The authors should describe how they avoided releasing unsafe images.
        \item We recognize that providing effective safeguards is challenging, and many papers do not require this, but we encourage authors to take this into account and make a best faith effort.
    \end{itemize}

\item {\bf Licenses for existing assets}
    \item[] Question: Are the creators or original owners of assets (e.g., code, data, models), used in the paper, properly credited and are the license and terms of use explicitly mentioned and properly respected?
    \item[] Answer: \answerYes{} % Replace by \answerYes{}, \answerNo{}, or \answerNA{}.
    \item[] Justification: All assets used for the main results are cited and used under their respective terms: Qwen$3$-VL-$8$B-Instruct (Apache 2.0); the M$3$DocRAG release code (Apache 2.0), with M$3$DocVQA questions/annotations and Wikipedia-derived documents governed by their upstream terms (the source documents are CC BY-SA 4.0); VisDoMSlide / VisDoMBench (SlideVQA subset under the NTT software evaluation license, research use only; validation-only evaluation and no redistribution); FRAMES (Apache 2.0); 2WikiMultiHopQA (Apache 2.0) and MuSiQue (CC BY 4.0), cited in Appendix~\ref{app:multihop}; DUDE (CC BY 4.0); TAT-QA (CC BY 4.0); and MMLongBench-Doc (data CC BY-NC 4.0 for research use; code Apache 2.0). Models used only in appendix audits (additional readers, model-based verifiers, and relation-verifier checkpoints) are used under their respective licenses. Upstream retrieval and packing artifacts in Table~\ref{tab:strict_upstream} (BM25, gte-Qwen2-7B-instruct and Qwen3-Embedding-0.6B retrievers, ColPali, reproductions of RAPTOR, Late Chunking, LumberChunker, HopRAG (MIT), and MoLoRAG, the LLM chunking baseline, and other frozen packets) are cited and used under their respective licenses. HiKEY upstream packets are the authors' own frozen HiKEY artifact, and the HiKEY-style packing in the agent harnesses is reimplemented in our codebase under a permissive license; no proprietary third-party checkpoints or weights, complete source documents, or complete benchmark datasets are redistributed; short attributed examples support the audits.
    \item[] Guidelines:
    \begin{itemize}
        \item The answer \answerNA{} means that the paper does not use existing assets.
        \item The authors should cite the original paper that produced the code package or dataset.
        \item The authors should state which version of the asset is used and, if possible, include a URL.
        \item The name of the license (e.g., CC-BY 4.0) should be included for each asset.
        \item For scraped data from a particular source (e.g., website), the copyright and terms of service of that source should be provided.
        \item If assets are released, the license, copyright information, and terms of use in the package should be provided. For popular datasets, \url{paperswithcode.com/datasets} has curated licenses for some datasets. Their licensing guide can help determine the license of a dataset.
        \item For existing datasets that are re-packaged, both the original license and the license of the derived asset (if it has changed) should be provided.
        \item If this information is not available online, the authors are encouraged to reach out to the asset's creators.
    \end{itemize}

\item {\bf New assets}
    \item[] Question: Are new assets introduced in the paper well documented and is the documentation provided alongside the assets?
    \item[] Answer: \answerYes{} % Replace by \answerYes{}, \answerNo{}, or \answerNA{}.
    \item[] Justification: The supplementary material includes an original strict admission reference module, validation code, prompts, an execution contract, aggregate registries, and compact per-qid static, component, and comparator metric files under Apache 2.0; the public release at \url{https://github.com/ShinJM-maker/ADMIT} adds the agent harness and experiment runners under the same license. The README documents the artifact layout, validation command, and scope; the LICENSE specifies the release license and third-party-asset attribution.
    \item[] Guidelines:
    \begin{itemize}
        \item The answer \answerNA{} means that the paper does not release new assets.
        \item Researchers should communicate the details of the dataset\slash code\slash model as part of their submissions via structured templates. This includes details about training, license, limitations, etc. 
        \item The paper should discuss whether and how consent was obtained from people whose asset is used.
        \item At submission time, remember to anonymize your assets (if applicable). You can either create an anonymized URL or include an anonymized zip file.
    \end{itemize}

\item {\bf Crowdsourcing and research with human subjects}
    \item[] Question: For crowdsourcing experiments and research with human subjects, does the paper include the full text of instructions given to participants and screenshots, if applicable, as well as details about compensation (if any)? 
    \item[] Answer: \answerNo{} % Replace by \answerYes{}, \answerNo{}, or \answerNA{}.
    \item[] Justification: The paper reports the annotation rubrics and procedures rather than the full instruction text. Two studies with external annotators are reported; the annotators volunteered without compensation, and no crowdsourcing platform was used. (i) ADMIT relation-support audit ($n{=}900$): three external annotators, independent labeling, reported majority vote; Fleiss' $\kappa{=}0.60$ (Appendix~\ref{app:audit_strat}). (ii) The formative interface validation uses the same three external annotators, opaque item IDs, counterbalanced interface order, $111/111$ task-cell coverage, and no missing responses. It is explicitly not presented as a representative user study. No personal or sensitive data is collected.
    \item[] Guidelines:
    \begin{itemize}
        \item The answer \answerNA{} means that the paper does not involve crowdsourcing nor research with human subjects.
        \item Including this information in the supplemental material is fine, but if the main contribution of the paper involves human subjects, then as much detail as possible should be included in the main paper. 
        \item According to the NeurIPS Code of Ethics, workers involved in data collection, curation, or other labor should be paid at least the minimum wage in the country of the data collector. 
    \end{itemize}

\item {\bf Institutional review board (IRB) approvals or equivalent for research with human subjects}
    \item[] Question: Does the paper describe potential risks incurred by study participants, whether such risks were disclosed to the subjects, and whether Institutional Review Board (IRB) approvals (or an equivalent approval/review based on the requirements of your country or institution) were obtained?
    \item[] Answer: \answerNo{}
    \item[] Justification: No IRB approval was sought. Voluntary external annotators evaluated only model outputs from public benchmarks, no personal data were collected, and under the authors' institutional criteria this minimal-risk evaluation did not require IRB review.
    \item[] Guidelines:
    \begin{itemize}
        \item The answer \answerNA{} means that the paper does not involve crowdsourcing nor research with human subjects.
        \item Depending on the country in which research is conducted, IRB approval (or equivalent) may be required for any human subjects research. If you obtained IRB approval, you should clearly state this in the paper. 
        \item We recognize that the procedures for this may vary significantly between institutions and locations, and we expect authors to adhere to the NeurIPS Code of Ethics and the guidelines for their institution. 
        \item For initial submissions, do not include any information that would break anonymity (if applicable), such as the institution conducting the review.
    \end{itemize}

\item {\bf Declaration of LLM usage}
    \item[] Question: Does the paper describe the usage of LLMs if it is an important, original, or non-standard component of the core methods in this research? Note that if the LLM is used only for writing, editing, or formatting purposes and does \emph{not} impact the core methodology, scientific rigor, or originality of the research, declaration is not required.
    %this research? 
    \item[] Answer: \answerYes{} % Replace by \answerYes{}, \answerNo{}, or \answerNA{}.
    \item[] Justification: The static control uses Qwen$3$-VL-$8$B-Instruct for both the initial read and RepairRead with multimodal bundles; images are present in $2{,}315/2{,}324$ initial-read artifacts and $1{,}155/1{,}162$ cached reporting-partition candidate-RepairRead artifacts. The final policy executes RepairRead only for the $180$ rejected initial answers. The dynamic contract uses the same model in text-only mode. The lexical, relation-aware, and citation-bound semantic text contracts inspect only OCR/text; image-region support is not verified. Model-based verifier calls and the offline relation check with Qwen$3$-VL-$8$B and $32$B (App.~\ref{app:shared_memory}) are reported separately. Authors used LLM-based assistants only for standard-tool tasks below the disclosure threshold defined in the NeurIPS 2026 Main Track Handbook.
    \item[] Guidelines:
    \begin{itemize}
        \item The answer \answerNA{} means that the core method development in this research does not involve LLMs as any important, original, or non-standard components.
        \item Please refer to our LLM policy in the NeurIPS handbook for what should or should not be described.
    \end{itemize}

\end{enumerate}\end{document}

%% file: tables/m3_complementary_metrics_final_contract_table.tex
% Final candidate-complete reporting-partition homogeneous-Qwen3 metrics (n=1162).
% Source metrics are registered in supplementary/results/results_registry_public.json.
\begin{table}[h]\centering\small\setlength{\tabcolsep}{6pt}
\caption{Complementary final-contract M$3$DocVQA answer scores. Metric definitions are given in the text.}
\label{tab:m3_complementary_metrics}
\begin{tabular}{l c c c}
\toprule
\theadrow Method & EM & F$_1$ & ANLS \\
\midrule
Vanilla single-pass & $40.10$ & $38.64$ & $37.85$ \\
Final-support $+$ retry & $40.36$ & $38.95$ & $38.12$ \\
\rowgood \textbf{ADMIT (proposed)} & $40.36$ & $38.95$ & $38.12$ \\
Every-q repair & $\mathbf{43.46}$ & $\mathbf{42.26}$ & $\mathbf{41.94}$ \\
\bottomrule
\end{tabular}
\end{table}